\documentclass{article}
\usepackage[preprint]{colm2026_conference}

\usepackage{microtype}
\usepackage{hyperref}
\usepackage{url}
\usepackage{booktabs}
\usepackage{algorithm}
\usepackage{algpseudocode}
\usepackage{graphicx}
\usepackage{amsmath}
\usepackage{amssymb}

\usepackage{lineno}
\setcitestyle{numbers,square,comma}

\definecolor{darkblue}{rgb}{0, 0, 0.5}
\hypersetup{colorlinks=true, citecolor=darkblue, linkcolor=darkblue, urlcolor=darkblue}

\title{Evolutionary Search for Epistatic Circuits in LLMs}

\author{Aviral Chawla \\
Vermont Complex Systems Institute \\
University of Vermont \\
Burlington, VT 05405, USA \\
achawla1@uvm.edu
\And
Giorgio Boccarella \\
Center for Microbial and Computational Biotechnology \\
Department of Biology, KU Leuven \\
Leuven, Belgium \\
giorgio.boccarella@kuleuven.be
\And
Juniper Lovato \\
Vermont Complex Systems Institute \\
University of Vermont \\
Burlington, VT 05405, USA \\
jlovato@uvm.edu
}

\begin{document}

\ifcolmsubmission
\linenumbers
\fi

\maketitle

\begin{abstract}
        We show that simple evolutionary search is an effective tool for discovering sparse, faithful circuits in language models. Circuit discovery aims to identify a small subgraph of edges that reproduces a model's behavior on a task. Attribution-based methods score each edge where the model is largely intact, and then assemble a circuit from the highest-scoring edges. However, an edge's importance can vary substantially once other edges are removed. These interactions call for evaluating each circuit as a whole, yet the space of candidate subgraphs is too vast to search exhaustively. We find that exhaustive search is unnecessary because the circuit fitness landscape is structured enough for local search to succeed. Our method, attribution-guided evolutionary search (AES), refines attribution-derived circuits under a fixed edge budget through simple edge swaps, or mutations, to find more faithful circuits. Across all nine model--task pairs we test from the Mechanistic Interpretability Benchmark (MIB), AES achieves the lowest circuit--model distance (CMD) of the compared methods, tied with EAP-IG in three pairs, while remaining robust to unseen prompt variations and name orderings. On indirect object identification (IOI) in Qwen-2.5, for example, AES raises held-out faithfulness from 0.33 to 0.83 while retaining only 0.1\% of the model's edges, with independent runs uncovering distinct, comparably faithful circuits. We use this Qwen-2.5 IOI circuit to examine how local search finds improvements missed by initial attribution ranking. First, mutations are epistatic. A swap that improves a circuit late in the evolutionary search can worsen it if it is applied at the start. This highlights why scoring edges in isolation can be misleading. Second, despite this context dependence, independent attribution-derived circuits lie on a slope leading to a common basin of high faithfulness, where diverse solutions are linked by fitness-preserving, near-neutral paths. Together, these results provide an evolutionary framework for understanding how faithful circuits are organized and related within a model.
\end{abstract}

\section{Introduction}

Understanding \textit{how} and \textit{why} a model produces certain behaviors is central to robust model safety and alignment \citep{bereska2024mechanistic, sharkey2025open, barez2026understanding}. Mechanistic interpretability seeks to explain and control these behaviors in ways that are both parsimonious and actionable. Circuit discovery is a core approach to this goal, aiming to localize, identify, and interpret the computational subgraph responsible for a given behavior \citep{wang2022ioi, conmy2023acdc, marks2024sparse, ameisen2025circuit}. A discovered circuit is only useful, however, if it is faithful---meaning it reproduces the model's task behavior when all edges outside the circuit are ablated.

Circuit discovery methods commonly construct circuits by assigning importance scores to individual components or edges \citep{nanda2023attribution, syed2023eap, kramar2024atp}, where each score estimates how much that element contributes to the behavior. For example, edge attribution patching with integrated gradients (EAP-IG) estimates edge importance by integrating gradients along an interpolation between clean and corrupted inputs \citep{hanna2024faith}. These scores are then used to retain the top edges within a specified budget while ablating the rest \citep{mueller2025mib}. However, edge importance is estimated while most other edges remain intact. When we remove the remaining edges, we change the computational context in which each edge was initially scored, which means an edge that contributes strongly in one configuration may contribute little in another \citep{wang2022ioi, mcgrath2023hydra, vaidyanathan2026curse}. As a result, single-edge importance estimates can break down, especially for sparse circuits.

Recent work has shown that the importance of a component, like an attention head or MLP, depends on its computational context in transformers \citep{mcgrath2023hydra, rushing2024explorations, vaidyanathan2026slaying}. For attention heads, \citet{vaidyanathan2026curse} show that when a head's importance depends on the state of other attention heads, activation patching can miss it entirely or overstate its importance. Similarly, \citet{tower2026epistatic} finds that attribution scores agree only moderately with an exhaustive decomposition of head interactions. The same context dependence applies to edges whose contributions are estimated one at a time (see Section \ref{sec:epistasis}). Together, these findings motivate a complex systems view of circuits, in which a circuit is evaluated as a whole rather than as the sum of its parts. Evaluating any one circuit as a whole is feasible; the difficulty lies in choosing which of all possible combinations to evaluate. A model with $M$ candidate edges has $2^M$ edge subsets, or $\binom{M}{k}$ configurations for a fixed budget $k$. Even for a tiny model like GPT-2-small ($M = 32{,}491$), evaluating each circuit is impossible. A search over whole circuits can therefore only be feasible if the space of configurations has enough underlying structure to lead it to substantially better circuits without evaluating them all.

This context dependence has a close counterpart in genetics. Consider flower color in the sweet pea \citep{bateson1909mendel}. Two genes encode enzymes for its pigment: enzyme A converts a precursor into an intermediate product, and enzyme B converts that intermediate into purple pigment. In a plant lacking both enzymes, a \textit{mutation} that restores enzyme A leaves the flower white; the same mutation in a plant that already has enzyme B turns it purple. Geneticists call this dependence \textit{epistasis}: the effect of a mutation depends on the genetic background (the rest of the genotype) in which it occurs \citep{phillips2008epistasis, domingo2019causes}. We can draw this analogy to circuit discovery---an edge's contribution may depend on the larger circuit configuration.

Because the effect of a mutation depends on its genetic background, we cannot assemble a functioning organism simply by combining genes that appear beneficial alone. How, then, does evolution find well-adapted organisms? Mutations introduce incremental changes to existing genotypes, and natural selection acts on the resulting organism as a whole. Whether such incremental changes can reach high fitness---and along which paths---depends on the structure of the underlying \textit{fitness landscape}. This landscape can be defined as the mapping from mutationally connected genotypes to their fitness \citep{wright1932roles, stadler2002fitness, poelwijk2011reciprocal}.

In the corresponding framework for circuit discovery, an edge configuration is a genotype, its outputs on the task prompts are its phenotype, and how closely those outputs match the full model's defines its fitness. We argue that rather than assembling a circuit piece by piece from static scores, we can start from a whole circuit and refine it through successive small changes, or mutations, and select those that make the circuit as a whole better.

Inspired by the evolutionary approach to successive refinement of existing genotypes, we introduce \textit{attribution-guided evolutionary search} (AES) for circuit discovery (Section \ref{sec:aes}). AES starts from an attribution-derived circuit of a fixed budget, such as one constructed by EAP-IG, and refines it over successive generations by proposing edge swaps, or mutations. Each candidate circuit is then evaluated as a whole, and the best candidate is retained for future refinements. Whole-circuit evaluation enables gradient-free optimization of any behavioral objective and naturally accounts for interactions among edges and nodes without enumerating combinations.

Local refinement substantially improves faithfulness. Across all nine model--task pairs we test from MIB \citep{mueller2025mib}, AES circuits achieve the lowest CMD of the methods we compare, tied with EAP-IG in three pairs (Table~\ref{tab:cmd}). Gains are largest at small budgets (Section~\ref{sec:performance}): on indirect object identification (IOI) at a 0.1\% edge budget, held-out faithfulness rises from $0.33$ to $0.83$ in Qwen-2.5 and from $0.21$ to $0.97$ in Llama-3.1 (means over three runs). Crucially, these gains are not an artifact of overfitting to the search prompts. For IOI, fixed AES circuits keep lower error than the baselines, on average across budgets, on unseen prompt templates and reversed name orders, and keep an advantage at the smallest budgets under an unseen counterfactual (Section~\ref{sec:robustness}).

We also find that repeated searches from the same starting circuit find distinct but comparably faithful circuits. On Qwen-2.5 IOI at a 0.1\% budget, three runs initialized from the same EAP-IG circuit share only 73--80\% of their edges with each other. That simple, successive mutations can improve faithfulness so dramatically is surprising; that repeated runs converge on distinct circuits is more surprising still. This raises two questions. Why does AES find more faithful circuits where attribution methods cannot? And how are the distinct circuits related to each other?

We borrow tools from evolutionary biology to take a closer look. We focus on the 0.1\% IOI circuit for Qwen-2.5 as a case study to understand the underlying fitness landscape. Addressing the first question, we find that mutations are nearly additive over single steps, which---combined with an accessible local slope---allows greedy search to descend smoothly into a low-loss basin. But why did attribution miss these circuits? Although mutations are nearly additive over single steps, substantial epistasis accumulates over longer search trajectories, much like in molecular evolution \citep{bridgham2009epistatic, shah2015contingency, starr2016epistasis}. A mutation that improves the circuit late in evolutionary search can be harmful if applied at the start. Consequently, we cannot simply assign individual edge importance. A ranking computed once can therefore be misleading over changing contexts, which is why attribution fails at small budgets.

Turning to the second question, we map the broader geometry of the fitness landscape. We find that attribution-derived circuits, such as those constructed by EAP-IG and CEAP, sit on a slope leading to a common basin, whereas searches from random circuits barely reduce the loss. Moreover, distinct refined circuits within this basin are reachable from one to another by a near-neutral path. This means we can mutate, one at a time, from a circuit to another circuit, without substantially increasing loss. These paths mirror neutral networks in biology \citep{schuster1994sequences, wagner2008robustness}. We find that all six final circuits, and every circuit along the greedy paths between them, share a set of 15 attention heads. The edges shared by every circuit are not enough on their own because shared edges only recover 60\% of the full circuits' improvement over the empty circuit. Faithful circuits at this budget are therefore not unique since the basin holds many distinct edge sets that share the same core heads.

In summary, we make the following contributions:
\begin{enumerate}
    \item \textbf{Attribution-guided evolutionary search (AES).} We introduce a local search method that refines attribution-derived circuits under a fixed edge budget using simple edge swaps evaluated on whole-circuit fidelity.
    \item \textbf{Faithful and diverse circuits.} We show that AES substantially improves faithfulness at small edge budgets while remaining robust to unseen prompt templates and name orderings. Across model--task pairs, refined circuits can differ substantially from their initialization (Jaccard similarity as low as $0.32$) and from one another across repeated runs (as low as $0.29$).
    \item \textbf{Epistasis across search trajectories.} We show that mutations are nearly additive locally, enabling greedy search to make progress, while epistasis accumulates over longer horizons. Static edge rankings therefore misjudge edge importance as the surrounding circuit changes, explaining why attribution breaks down at high sparsity.
    \item \textbf{A connected fitness landscape.} We show that attribution-derived circuits sit on a slope descending into a common low-loss basin, whereas random initializations lie on flat regions of the landscape. Within the basin, distinct faithful circuits are linked by near-neutral paths.

\end{enumerate}

Together, these results characterize the fitness landscape of a task circuit. Even within a search space exceeding $10^{100}$ possible circuits at small budgets, the landscape we map is surprisingly structured. Our findings offer a proof of concept that local search can uncover faithful circuits hidden from static attribution. What, then, should we make of the interpretability of these circuits? While prior work has shown that multiple circuits can explain the same behavior \citep{meloux2025everything}, we show that these solutions are not unrelated. AES-refined circuits occupy a common basin connected by near-neutral paths. More broadly, these results suggest the usefulness of the language and methods of evolutionary biology to study the complex systems of model circuits.

\section{Related Work}

\paragraph{Circuit discovery.} Early circuits were traced manually through targeted interventions, as in the IOI circuit of GPT-2 \citep{wang2022ioi}. ACDC automated this process by using activation patching to test proposed edge removals one at a time \citep{conmy2023acdc}. Edge attribution patching (EAP) made discovery substantially cheaper by approximating intervention effects with gradients \citep{syed2023eap}; EAP-IG further improved its faithfulness by integrating gradients along an interpolation between the clean and corrupted inputs \citep{hanna2024faith}. More recent methods refine this pipeline: CEAP \citep{ceap2026} changes how attribution scores are computed, while Edge Pruning \citep{bhaskar2024edgepruning} and MAttr \citep{arora2026matryoshka} instead learn a sparse mask over the graph by optimization, MAttr with nested masks shared across budgets. MIB compares these methods on shared tasks and models \citep{mueller2025mib}. Our work builds on attribution methods by using their circuits as a starting point, a warm start. Then, instead of relying on a static ranking or a continuous relaxation, AES performs discrete local search under a fixed edge budget. Although more computationally intensive than attribution alone, this search allows us to (a) demonstrate the faithfulness gains achievable at high sparsity and (b) investigate the underlying landscape structure that permits such gains.

\paragraph{Interactions and attribution.}
Prior work shows that a component's causal effect depends on the rest of the model. In some cases when one component is ablated, others can compensate for it through self-repair \citep{mcgrath2023hydra, rushing2024explorations}. \citet{vaidyanathan2026curse} show that conditional dependencies among components can cause activation patching to conceal conditional contributions or inflate apparent importance. WISE formalizes set-dependent causal effects, and JuntaLearner uses these effects for interaction-aware circuit discovery \citep{vaidyanathan2026slaying}. \citet{tower2026epistatic} decomposes combinatorial attention-head perturbations into individual, pairwise, and higher-order effects using Walsh--Hadamard analysis. These studies show, through static analysis, that component interactions matter for collective behavior. In this paper, we examine edge-level interactions dynamically across the fitness landscape of sparse circuit configurations. We investigate (a) how edge effects shift along search trajectories, (b) which mutational paths remain accessible to a circuit candidate, and (c) how landscape geometry shapes local search.

\paragraph{Multiplicity and evaluation.}
A circuit is typically evaluated by how well it reproduces full-model behavior when all remaining edges are ablated, yet this criterion rarely isolates a unique solution. \citet{meloux2025everything} show that many distinct circuits can similarly reproduce the full model's behavior. Each of these circuits admits several valid interpretations, so mechanistic explanations are not identifiable from behavior alone. This resembles the Rashomon effect, where many models fit the data equally well \citep{breiman2001statistical}. As an example, discovered circuits also vary with prompt templates \citep{ceap2026} and depend on the choice of ablation strategy \citep{miller2024transformer, zhang2023towards}. For this paper, we pin our primary evaluation to the MIB benchmark, while adding out-of-distribution prompt and corruption checks. Crucially, we go beyond documenting multiplicity to map how distinct, comparably faithful circuits are organized relative to one another.

\paragraph{Genetics and evolutionary search.}
Genetics provides a principled framework for relating component configurations, their phenotypic effects, and their consequences for fitness. A fitness landscape maps each genotype to its fitness \citep{wright1932roles, stadler2002fitness}, and epistasis shapes its ruggedness and accessibility of the adaptive paths \citep{weinreich2005perspective, poelwijk2011reciprocal, devisser2014empirical}. Genotypes that share a phenotype can form neutral genotype networks, connected by single mutations that leave fitness largely unchanged \citep{schuster1994sequences}. \citet{wagner2008robustness} shows how such networks reconcile robustness with evolvability. Mutation and selection are also well-established tools for optimization \citep{eiben2015introduction}. We synthesize these perspectives together. AES uses mutation and selection to refine circuits, and we use methods from evolutionary biology to understand why and how it is able to traverse the underlying landscape.

\section{Background}
In this section we will walk through conventions and frameworks in circuit discovery and evolutionary biology, and how we will employ them in our work. We borrow these conventions from prominent works in their respective fields.

\subsection{Circuit Discovery}
The goal of circuit discovery is to identify a small subgraph of a model that reproduces the model's behavior on a task. We define each of these elements in turn.

\paragraph{Computational graphs.}
We represent a frozen transformer $\mathcal{M}$ as a directed acyclic graph $G = (V, E)$, which specifies the granularity of our interventions. Nodes, or vertices, correspond to model components such as: input embeddings, attention heads, MLPs, and output logits. Also, because an attention head reads its query, key, and value inputs separately, each of these targets receives its own edges. While nodes can be defined at finer granularity (such as individual neurons), we only work at the component level.

A \emph{circuit} is a retained edge set $S \subseteq E$ that performs the computation while all edges not in $S$ are removed. We later discuss how these edges are removed, or ablated, but the model weights remain frozen.

In other words, a circuit is a binary ablation mask $z\in\{0,1\}^{E}$,
\begin{equation}
    z_e(S)=\mathbb{1}\{e\notin S\},
    \qquad
    S(z)=\{e\in E : z_e=0\},
\end{equation}
where $z_e=1$ indicates that edge $e$ is ablated. The full model corresponds to $S=E$ and the empty circuit to $S=\varnothing$. A circuit's \emph{budget} is the fraction of edges it retains, $\kappa=|S|/|E|$, which we typically report as a percentage. Following MIB, we evaluate budgets $\kappa\in\{0.1, 0.2, 0.5, 1, 2, 5, 10, 20, 50, 100\}\%$. For scale, GPT-2-small has $|E|=32{,}491$ edges, so a 0.1\% circuit retains 32 edges.

\paragraph{Tasks.} A task is the behavior we want to isolate in the model. For example, in Indirect Object Identification (IOI) from the MIB benchmark \citep{mueller2025mib}, a representative prompt is ``Nick and John spent some time at the car dealership. Nick offered a nail to \underline{\phantom{x}}.'' Here, the correct answer is ``John,'' the indirect object of the sentence. Beyond IOI, we also evaluate on MIB's multiple-choice QA, arithmetic, and ARC tasks.

We cannot yet isolate the task computation from a single prompt alone. The model also needs to compute other unrelated tasks to predict the correct next token, such as tracking syntax or predicting that a name comes next. We therefore pair each clean prompt with a counterfactual prompt that alters only the information determining the answer. For IOI, we use the counterfactual implemented in MIB, which replaces the second mention of the subject with the indirect object: ``Nick and John spent some time at the car dealership. John offered a nail to \underline{\phantom{x}}.'' This counterfactual preserves the sentence structure while flipping the correct answer from ``John'' to ``Nick,'' allowing us to isolate IOI specific computation. As a note, this name-flip is one of several ways to build a counterfactual. We later discuss a different counterfactual structure for our robustness checks (Section \ref{sec:robustness}).

Formally, a task $\mathcal{T}$ is a distribution over paired examples
\begin{equation}
    d_p=(x_p,\tilde{x}_p,t_p^{+},t_p^{-}),
\end{equation}
where $x_p$ is the clean prompt, $\tilde{x}_p$ is its counterfactual, and $t_p^{+}$ and $t_p^{-}$ are the correct and contrast next tokens (``John'' and ``Nick'' above). Following MIB, we partition examples into a training set $\mathcal{D}_{\mathrm{tr}}=\{d_p\}_{p=1}^{P}$ and a disjoint test set $\mathcal{D}_{\mathrm{te}}$.

\paragraph{Counterfactual edge ablation.}

Let $h_u(x)$ denote the output of node $u$ on input $x$. Because components read from and write to the residual stream additively, the input to any downstream component $v$ is the sum of its incoming edges, $\mathrm{in}_v(x)=\sum_{u:(u,v)\in E}h_u(x)$. This property makes ``masking'', or ablating, edges well defined since we can replace individual edge contributions. To evaluate a circuit $S$, we first run the full model on the counterfactual prompt $\tilde{x}$ and cache every node output $h_u(\tilde{x})$. We then run the model on the clean prompt $x$ where we replace each ablated edge's contribution with its cached counterfactual value:

\begin{equation}
    \mathrm{in}^{S}_v(x;\tilde{x})
    =\sum_{u:(u,v)\in E}
    \Bigl[(1-z_{uv})\,h^{S}_u(x;\tilde{x}) + z_{uv}\,h_u(\tilde{x})\Bigr],
\end{equation}

where $h^{S}_u(x;\tilde{x})$ is node $u$'s output recomputed from its own intervened inputs. This means retaining an edge preserves the computational connection (but not the old activations, since ablations propagate downstream). We denote the resulting output logits by $\mathcal{M}_S(x;\tilde{x})$. Following MIB, we prune any edges that do not lie on a directed path from the inputs to the logits.

\paragraph{Behavior and faithfulness.}
We measure task behavior on prompt $p$ via the logit difference between the correct token $t_p^+$ and the contrast token $t_p^-$,

\begin{equation}
    \Delta_p(S)
    =\bigl[\mathcal{M}_S(x_p;\tilde{x}_p)\bigr]_{t_p^{+}}
    -\bigl[\mathcal{M}_S(x_p;\tilde{x}_p)\bigr]_{t_p^{-}},
    \label{eq:logit-diff}
\end{equation}

which in the IOI example above is the logit of ``John'' minus the logit of ``Nick.'' The full-model logit difference, $\Delta^\star_p=\Delta_p(E)$, serves as the target for each prompt $p$. In the empty circuit $S=\varnothing$, every edge carries its counterfactual value, so $\Delta_p(\varnothing)$ is typically negative. Our goal is to find a sparse circuit that matches $\Delta^\star_p$ across prompts.

For a dataset $\mathcal{D}$, let $F_{\mathcal{D}}(S)=\frac{1}{|\mathcal{D}|}\sum_{p\in\mathcal{D}}\Delta_p(S)$ denote the mean logit difference. Following \citet{mueller2025mib}, we report normalized faithfulness,

\begin{equation}
    \operatorname{Faith}_{\mathcal{D}}(S)
    =\frac{F_{\mathcal{D}}(S)-F_{\mathcal{D}}(\varnothing)}
          {F_{\mathcal{D}}(E)-F_{\mathcal{D}}(\varnothing)}.
    \label{eq:faith}
\end{equation}

Provided the denominator is nonzero, the full model has faithfulness $1$ and the empty circuit has faithfulness $0$. Faithfulness is unbounded: a circuit can overshoot the full model ($>1$) or fall below the empty circuit ($<0$). Because it is computed from mean logit differences, a circuit can also score near $1$ while positive and negative per-prompt errors cancel. Due to this, AES optimizes a per-prompt error objective during search (Section~\ref{sec:aes}, Eq.~\ref{eq:aes-loss}). We reserve faithfulness for evaluation and comparison.

\paragraph{Metrics.}
We summarize faithfulness across budgets for each model--task pair. Let $f(\kappa)=\operatorname{Faith}_{\mathcal{D}_{\mathrm{te}}}(S_\kappa)$ denote the held-out faithfulness of the circuit at budget $\kappa\in(0,1]$, with $f(1)=1$. Following MIB, the integrals below are approximated with the trapezoidal rule over the evaluated budgets:
\begin{enumerate}
    \item \textbf{Circuit performance ratio (CPR)} \citep{mueller2025mib} is the area under the faithfulness curve, $\int_0^1 f(\kappa)\,d\kappa$. Because CPR rewards faithfulness above $1$, a higher score does not necessarily reflect closer agreement with the full model.
    \item \textbf{Circuit--model distance (CMD)} \citep{mueller2025mib} is the area between the faithfulness curve and the full-model reference, $\int_0^1 |1-f(\kappa)|\,d\kappa$. Lower is better, with $0$ indicating exact agreement across budgets.
\end{enumerate}

\subsection{Genetics and Circuits}
\label{sec:background-genetics}

\paragraph{Mutation effects and epistasis.}
We treat a circuit $S$ as a \emph{genotype} and its loss $\mathcal{L}(S)$ (Eq.~\ref{eq:aes-loss}) as its fitness, with lower loss meaning higher fitness. In this language, a mutation $a$ swaps one active edge for one ablated edge to give a new circuit $a(S)$. The effect of $a$ on background $S$ is the resulting reduction in loss,
\begin{equation}
    \delta_a(S)=\mathcal{L}(S)-\mathcal{L}\bigl(a(S)\bigr),
\end{equation}
so a beneficial mutation has $\delta_a>0$. If $\delta_a$ never depends on $S$, then edges contribute independently and we can always score each edge alone. If not, we find \emph{epistasis}. Epistasis is this dependence on the background, or presence of a prior mutation \citep{phillips2008epistasis}. For two mutations $a$ and $b$,
\begin{equation}
    \varepsilon_{ab}(S)=\delta_a\bigl(b(S)\bigr)-\delta_a(S)
\end{equation}
measures how applying $b$ first changes the effect of $a$. If $b$ changes only how much $a$ helps, the interaction is \emph{magnitude epistasis}; if $\delta_a(S)$ and $\delta_a(b(S))$ have opposite signs, it is \emph{sign epistasis} \citep{weinreich2005perspective}.

\paragraph{Fitness landscapes, adaptive walks, and neutral networks.}
We can connect every (fixed-budget) circuit to all circuits reachable by a single mutation on a high-dimensional graph. The loss $\mathcal{L}(S)$ for each candidate on this graph defines the local \emph{fitness landscape} \citep{wright1932roles, stadler2002fitness}. An \emph{adaptive walk} is a sequence of mutations that strictly decreases loss at each step. Epistasis plays an important role in how an adaptive walk can navigate a fitness landscape. When mutations are largely additive, adaptive walks descend smoothly toward high-fitness regions, or \emph{basins}; reciprocal sign epistasis, where each of two mutations is harmful alone but beneficial together, can make landscapes rugged and trap walks in suboptimal local minima \citep{poelwijk2011reciprocal}. Finally, distinct genotypes that achieve comparable fitness can form a \emph{neutral network}---a set of circuits connected by mutations that largely preserve the fitness along each step \citep{schuster1994sequences, wagner2008robustness}. In our analysis, we ask whether distinct faithful circuits are connected by \emph{near-neutral paths}. We test if we can find sequences of single-edge swaps along which loss never rises substantially above that of the endpoints.

\section{Attribution-guided Evolutionary Search (AES)}\label{sec:aes}

Attribution methods such as EAP-IG estimate each edge's importance once where the rest of the model remains largely intact. When we remove most of the graph to form a sparse circuit, we alter that computational context \citep{vaidyanathan2026curse, tower2026epistatic}. High-scoring edges can lose their effect once supporting connections are ablated, while low-scoring edges can become essential. Inspired by these findings, we consider methods that allow us to evaluate each candidate circuit as a whole.

\paragraph{Idea:} We \emph{refine} an attribution-derived circuit through small local edits, and score each candidate as a whole. With this, we can capture interactions among retained edges without estimating them explicitly. We propose \emph{attribution-guided evolutionary search} (AES) where we start from an attribution-derived circuit and successively mutate for $T$ generations to find a more faithful circuit. We summarize the recipe in Algorithm~\ref{alg:aes}.

\begin{algorithm}
\caption{Attribution-guided evolutionary search (AES)}
\label{alg:aes}
\begin{algorithmic}[1]
\Require warm-start circuit $S_0$ with $B$ edges, edge attribution scores $a$,
         training prompts $\mathcal{D}_{\mathrm{tr}}$, generations $T$, children per generation $\lambda$
\State $S \gets S_0$
\For{$t = 1, \dots, T$}
    \State $S_1, \dots, S_\lambda \gets \textsc{Mutate}(S, a)$
        \Comment{each adds and removes the same number of edges}
    \State $S^\star \gets \arg\min_{S' \in \{S_1, \dots, S_\lambda\}} \mathcal{L}(S')$
        \Comment{Eq.~\eqref{eq:aes-loss}, on $\mathcal{D}_{\mathrm{tr}}$}
    \If{$\mathcal{L}(S^\star) < \mathcal{L}(S)$}
        \State $S \gets S^\star$
            \Comment{accept only strict improvements}
    \EndIf
\EndFor
\State \Return $S$
\end{algorithmic}
\end{algorithm}

\subsection{Overview}

\paragraph{Warm Start.} We initialize AES from the EAP-IG circuit selected by MIB at budget $\kappa$ (the exact EAP-IG baseline reported in our tables). Each mutation removes as many edges as it adds, so every candidate contains at most $B$ edges after pruning, where $B = |S_0|$ is the number of edges the warm start selects, including dangling edges that pruning later removes (for Qwen-2.5 IOI at 0.1\%, $B=128$, of which 112 are active). Other attribution-derived circuits (such as CEAP) also serve as effective warm starts, whereas random initializations make poor progress. We discuss this more in Section~\ref{sec:landscape}.

\paragraph{Mutations.} At each generation, we produce $\lambda$ candidate circuits by modifying the current circuit, or \emph{parent}. AES proposes new candidates using two mutation operators:
\begin{itemize}
    \item \textbf{Swap} (probability $\pi$): add one ablated edge, on path, and remove one active edge from the circuit.
    \item \textbf{Route} (probability $1-\pi$): select an intermediate component not currently on any input-to-logits path, add one incoming edge from a node reachable from the input and one outgoing edge to a node that reaches the logits, and remove two active edges from the circuit.
\end{itemize}
Routing mutation allows us to find new components during search, which an edge swap does not consistently do. Finally, we keep any dangling edges during generation, but prune them during evaluation.

\paragraph{Proposals.} For possible mutations, AES proposes, with probability $\rho$, each edge in proportion to its absolute attribution score; with probability $1-\rho$, AES samples uniformly at random. This mixture leverages the attribution ranking as a prior without confining search.

\paragraph{Objective.}
We score each candidate circuit by its mean absolute deviation from the full model's logit differences across training prompts:
\begin{equation}
    \mathcal{L}(S)=\frac{1}{|\mathcal{D}_{\mathrm{tr}}|}\sum_{p\in\mathcal{D}_{\mathrm{tr}}}\bigl|\Delta_p(S)-\Delta^\star_p\bigr|.
    \label{eq:aes-loss}
\end{equation}
Unlike aggregate faithfulness (Eq.~\eqref{eq:faith}), which compares only mean logit differences, this objective penalizes errors on every prompt, so positive and negative errors cannot cancel.

\paragraph{Selection.}
Given candidates $S_1,\ldots,S_\lambda$ mutated from the parent circuit $S$, we select the candidate with the lowest-loss,
\begin{equation}
    S^\star\in\operatorname*{arg\,min}_{S'\in\{S_1,\ldots,S_\lambda\}}\mathcal{L}(S'),
\end{equation}
and accept it if and only if $\mathcal{L}(S^\star)<\mathcal{L}(S)$. Accepted mutations therefore strictly decrease training loss. AES is an elitist $(1+\lambda)$ evolutionary search \citep{eiben2015introduction}, related to the budget-preserving search of \citet{sieberling2025evopress}. Across all models and tasks, we set $\lambda=5$, $T=800$ ($4{,}000$ candidate evaluations per run), $\pi=0.7$, and $\rho=0.5$ (implementation details in Appendix~\ref{app:aes}). We use training prompts $\mathcal{D}_{\mathrm{tr}}$ for search; all reported benchmark evaluations (faithfulness, CPR, and CMD) are computed on the disjoint test set $\mathcal{D}_{\mathrm{te}}$.

\section{Finding Faithful Circuits}\label{sec:performance}
\begin{figure}[H]
    \centering
    \includegraphics[width=0.95\linewidth]{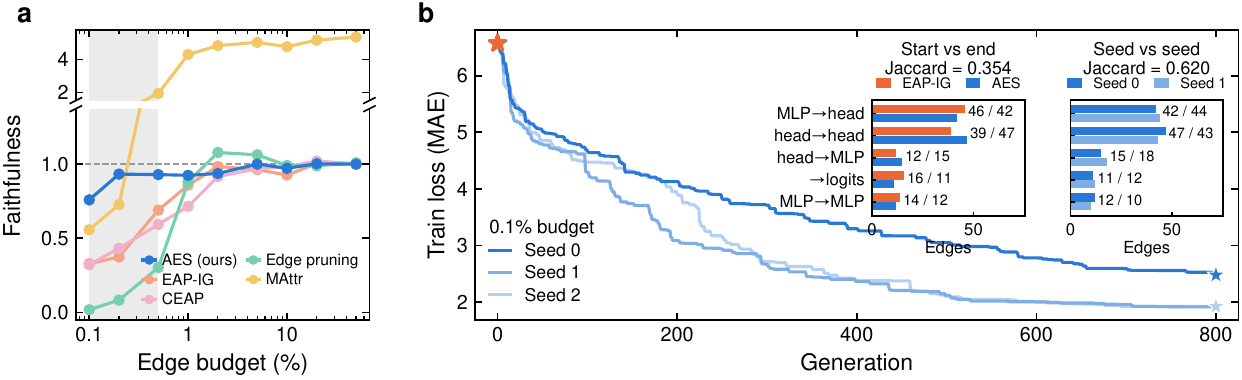}
    \caption{\textbf{AES finds faithful and distinct circuits (Qwen-2.5-0.5B, IOI).}
\textbf{(a)} Faithfulness on the held-out test split ($n = 1{,}000$) against the edge budget (percentage of all $179{,}749$ edges). The dashed line marks the full model (faithfulness $= 1$); grey band shows the small budget regime ($\le 0.5\%$). AES reaches 0.76 at 0.1\% (for seed 0; 0.83 mean over three seeds), against 0.33 for EAP-IG and 0.02 for edge pruning. MAttr overshoots full-model faithfulness, so its values are shown above the broken axis.
\textbf{(b)} AES training loss (mean absolute error between circuit and full-model logit difference over
training prompts) at the 0.1\% budget. We show three runs from the same EAP-IG circuit (star). Insets compare edge types of the EAP-IG start and the seed-0 AES circuit (Jaccard 0.35), and of seeds 0 and 1 (Jaccard 0.62). Each run replaces 40--48\% of the starting edges, and the runs share 73--80\% of their edges with each other.}
    \label{fig:qwen_ioi}
\end{figure}

We observe that refining attribution-derived circuits by local search substantially improves their faithfulness at the task, especially for smaller circuits. We evaluate AES on nine model--task pairs from MIB \citep{mueller2025mib} (listed in Table~\ref{tab:cmd}). These tasks are IOI \citep{wang2022ioi}, multiple-choice QA (MCQA) \citep{wiegreffe2025answer}, arithmetic addition and subtraction \citep{stolfo2023mechanistic, nikankin2025arithmetic}, and ARC-Easy and ARC-Challenge \citep{clark2018think}. Models are GPT-2-small \citep{radford2019gpt2}, Qwen-2.5-0.5B \citep{qwen2024qwen}, and Llama-3.1-8B \citep{grattafiori2024llama}. At each budget, AES refines the default EAP-IG circuit for $T=800$ generations on three different seeds to ensure reproducibility. All reported faithfulness and CMD scores are evaluated on the held-out test split $\mathcal{D}_{\mathrm{te}}$.

AES achieves the lowest CMD across all nine model--task pairs, tied with EAP-IG in three (Table~\ref{tab:cmd}). We see stronger reductions in CMD where attribution methods perform the weakest, for instance, on MCQA and ARC CMD falls from 0.10--0.16 for EAP-IG to 0.00--0.02 for AES. On tasks where EAP-IG is already faithful, such as IOI in Qwen-2.5 and Llama-3.1, or arithmetic, we only see modest improvements. Another thing to keep in mind is that MAttr has the highest CPR on every pair but the worst CMD, because its circuits overshoot faithfulness (Figure~\ref{fig:qwen_ioi}a). Appendix~\ref{app:faithfulness} reports full CPR scores and active edge counts.

As mentioned before, AES sees its largest gain for sparse budgets. On IOI in Qwen-2.5-0.5B (Figure~\ref{fig:qwen_ioi}a), the EAP-IG circuit at a 0.1\% budget reports $0.33$ faithfulness, and Edge Pruning reports $0.02$. AES raises held-out faithfulness to $0.83$ (mean over three runs). These improvements are not contingent on the EAP-IG warm start; we see similar improvements when we start from CEAP at the same 0.1\% budget (Appendix~\ref{app:warmstart}). Searches from random circuits, on the other hand, barely improve (Section~\ref{sec:landscape}).

\begin{table}[t]
\centering
\caption{Circuit--model distance (CMD, lower is better) on MIB tasks. CMD~\citep{mueller2025mib} measures the area between the faithfulness curve and perfect faithfulness. We evaluate EAP-IG-inputs~\citep{hanna2024faith}, CEAP~\citep{ceap2026}, MAttr~\citep{arora2026matryoshka}, and edge pruning~\citep{bhaskar2024edgepruning} using the MIB pipeline. At each budget, AES refines the corresponding EAP-IG-inputs circuit; we report the first of three runs (Appendix~\ref{app:seeds}). The lowest score in each column is in \textbf{bold} and the runner-up is \underline{underlined}.}
\label{tab:cmd}
\small
\setlength{\tabcolsep}{0pt}
\begin{tabular*}{\textwidth}{@{\extracolsep{\fill}}l*{9}{c}}
\toprule
 & GPT-2 & \multicolumn{2}{c}{Qwen-2.5} & \multicolumn{6}{c}{Llama-3.1} \\
\cmidrule(lr){2-2}\cmidrule(lr){3-4}\cmidrule(l){5-10}
Method & IOI & IOI & MCQA & IOI & MCQA & Arith.\,$+$ & Arith.\,$-$ & ARC-E & ARC-C \\
\midrule
EAP-IG-inputs & 0.03 & \textbf{0.01} & 0.10 & \textbf{0.01} & 0.12 & \underline{0.01} & \textbf{0.00} & 0.16 & 0.12 \\
CEAP & 0.03 & \underline{0.02} & \underline{0.05} & \textbf{0.01} & 0.14 & \underline{0.01} & \underline{0.01} & 0.15 & 0.14 \\
MAttr & 7.89 & 3.14 & 6.28 & 7.41 & 7.00 & 4.78 & 5.94 & 8.22 & 7.98 \\
Edge pruning & \underline{0.02} & \underline{0.02} & 0.08 & \underline{0.03} & \underline{0.08} & 0.02 & \underline{0.01} & \underline{0.07} & \underline{0.09} \\
AES (ours) & \textbf{0.01} & \textbf{0.01} & \textbf{0.00} & \textbf{0.01} & \textbf{0.01} & \textbf{0.00} & \textbf{0.00} & \textbf{0.02} & \textbf{0.01} \\
\bottomrule
\end{tabular*}
\end{table}

\subsection{Robustness on IOI}
\label{sec:robustness}

\begin{figure}[h]
    \centering
    \includegraphics[width=0.9\linewidth]{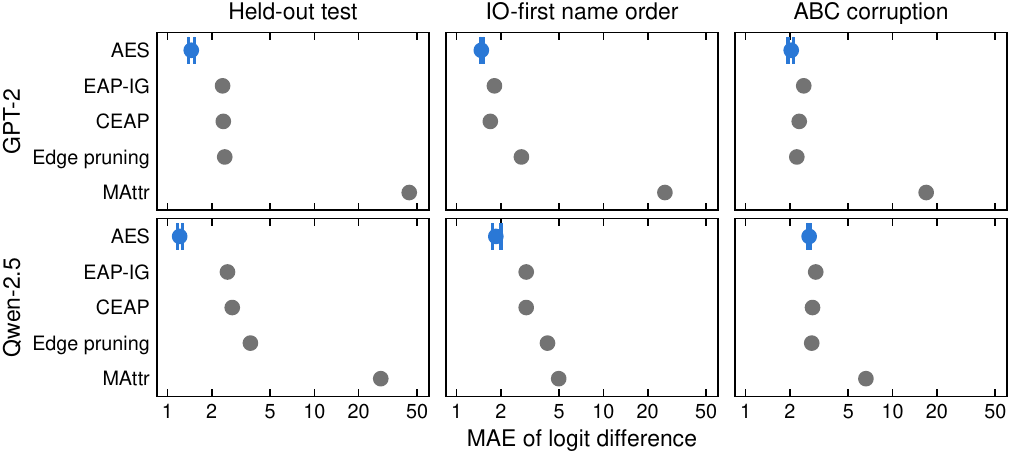}
    \caption{\textbf{AES gains transfer to held-out prompts and new name orders.} Each point shows the mean absolute error of the logit difference, averaged over the nine edge budgets. For AES, we show the mean (dot) and the min--max range (bar) across three seeds. We evaluate each fixed circuit in three settings never seen during search.
    \textbf{Left}: MIB's test split, whose templates are unseen during search. \textbf{Middle}: the same prompts with the indirect object named first (all search prompts name the subject first). \textbf{Right}: the ABC counterfactual, which replaces the subject's second mention with a third name instead of the indirect object's.}
    \label{fig:ioi_robust}
\end{figure}

We want to test if circuits recovered by AES are robust to changes in prompts, or to a choice of counterfactual, compared to circuits constructed by other methods. For this, we choose to focus on the IOI task \citep{wang2022ioi}. IOI is the most studied task and prior work has introduced methods to evaluate robustness, such as changes to the prompt template, the name order, and the choice of counterfactual \citep{zhang2023towards, miller2024transformer, rai2026data}. Our evaluations, therefore, focus on IOI task circuits for GPT-2 and Qwen-2.5. For these evaluations, we keep each circuit fixed, as found during training on training data, and evaluate it in three settings never seen during search (Figure~\ref{fig:ioi_robust}).

\paragraph{Unseen templates.}
MIB's test split uses different template wordings from those in the training split, so all results so far already measure transfer to new templates.

\paragraph{Unseen name order.}
Following \citet{wang2022ioi}, we reverse the order in which the two names first appear, so the indirect object is named first. We keep the counterfactual rule and the correct answer unchanged. The advantage of AES carries over. At a 0.1\% budget, AES reaches a faithfulness of 0.29 on GPT-2 and 0.62 on Qwen-2.5, compared with 0.10 and 0.31 for EAP-IG, and it has the lowest CMD of all methods on both models (0.006 and 0.014).

\paragraph{Unseen counterfactual.}
Changing the counterfactual is a stronger test, because it changes what the circuit is asked to explain. We replace the S2$\to$IO flip with the ABC counterfactual, which substitutes a third name for the subject's second mention: ``Nick and John went to the store. Nick gave a bag to'' is paired with ``Nick and John went to the store. Mary gave a bag to''. We recompute the full-model and empty-circuit baselines under this counterfactual. Under this evaluation, every method loses most of its faithfulness. AES mostly keeps its advantage at the smallest budgets, for instance, at 0.1\%, it reaches 0.34 on Qwen-2.5, against 0.15 for EAP-IG. Other than that, we see that AES does not remarkably outperform any other method under the unseen counterfactual. We discuss this more in Section~\ref{sec:limitations}.

Taken together, these results show that circuits discovered by AES are robust to unseen templates and name orderings. For a different counterfactual, on the other hand, AES remains tied to the counterfactual used for training like any other baseline we compare.

\subsection{Independent searches find different circuits}
\label{sec:circuit-diversity}
AES finds more faithful circuits consistently across different seeds. How similar are refined circuits to the starting circuit? How similar are they to each other? We show that repeated runs from the same starting circuit converge to distinct, yet comparably faithful circuits. On Qwen-2.5 IOI at a 0.1\% budget ($B = 128$ edges), three independent AES runs each replace 40--48\% of the starting EAP-IG edges and share only 73--80\% of their edges with one another, while reaching comparable faithfulness (Figure~\ref{fig:qwen_ioi}b). Despite these differences, the three circuits share 88 edges, 25 of which are absent from the warm start and were found independently by every run. This pattern, of distinct circuits, holds across most model--task pairs at small budgets. Refined circuits diverge from their warm start (Jaccard similarity as low as $0.32$) and from one another (as low as $0.29$; Appendix~\ref{app:diversity}).

We know that multiple circuits can explain the same behavior \citep{meloux2025everything}, but it is still surprising that local search from a single starting circuit recovers several distinct, equally faithful ones. This raises two questions. First, how and why does local search recover more faithful circuits where attribution scoring does not? Is local search even needed? Second, how are these distinct circuits related to one another? Are there many such arbitrary circuits?

\section{Circuit Fitness Landscape}
We answer both questions by borrowing tools from evolutionary biology to study the fitness landscape of circuits (Section~\ref{sec:background-genetics}). The fitness landscape maps each genotype, here a circuit, to its fitness. Two circuits are neighbors in this space if they are connected by a single mutation. Each model, task, and edge budget has its own landscape. Its shape determines both local accessibility (what local search can reach and whether improving mutations exist at each step), and global structure (whether distinct solutions occupy isolated optima or a shared basin). Because these analyses require many circuit evaluations, we use IOI in Qwen-2.5 at a 0.1\% edge budget as our case study.

\subsection{Epistasis accumulates along search}\label{sec:epistasis}

\begin{figure}[t]
    \centering
    \includegraphics[width=\linewidth]{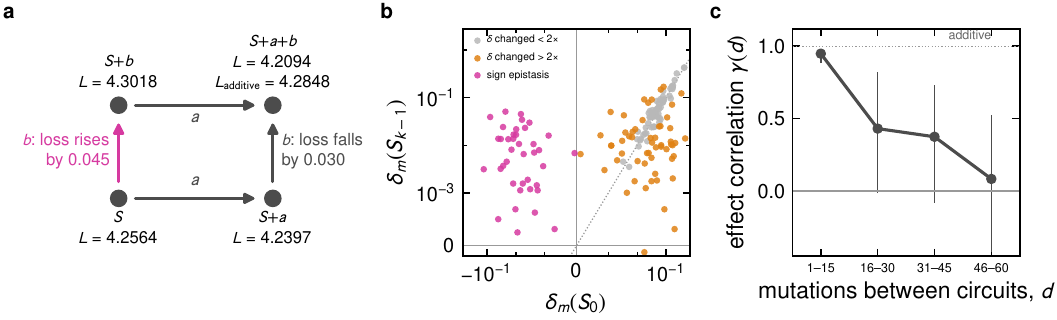}
    \caption{\textbf{Mutation effects are nearly additive over single steps, but epistasis accumulates over longer search trajectories.} Qwen-2.5, IOI, 0.1\% budget (three runs from the EAP-IG warm start). $\delta_m(S)$ is the reduction in training loss when mutation $m$ is applied to circuit $S$. \textbf{(a)}~An example of sign epistasis between two consecutive mutations. On its own, $b$ raises the loss by 0.045 (magenta), but when it is applied after $a$, it reduces the loss by 0.030. $L_\mathrm{additive}$ is the loss if $a$ and $b$ act independently. \textbf{(b)}~The effect of each mutation when applied directly to the warm start, $\delta_m(S_0)$, compared with its effect where search accepted it, $\delta_m(S_{k-1})$. Grey points show little or no magnitude epistasis (changes within a factor of 2). Orange points show strong magnitude epistasis (changes of more than a factor of 2). Magenta points show sign epistasis, where the mutation worsens the warm-start circuit. Symmetric-log axes; dotted line, $y=x$. \textbf{(c)}~Epistasis accumulates as the mutation distance $d$, the number of mutations accepted before $m$, increases. $\gamma(d)$ is the Spearman correlation across mutations between $\delta_m(S_0)$ and $\delta_m(S_{k-1})$, for the mutations in (b) binned by $d$. $\gamma=1$ (dotted) means the mutations are purely additive. Bars show 95\% bootstrap intervals.}
    \label{fig:epistasis}
\end{figure}

AES is motivated by the idea that a circuit cannot be assembled piece by piece from individual edge scores, and must instead be evaluated as a whole. But trivially, a circuit discovered through local search is the top $B$ edge set of \emph{some} ranking. The useful question is whether a ranking can be computed \emph{without} already knowing the answer, by scoring each edge once in a fixed context. Attribution methods score every edge in the full model, and then construct a circuit from the top $B$ edges, in which most of each edge's original neighbors are absent. The ranking is therefore only reliable if an edge's contribution does not depend on other edges. Formally, the loss must decompose into independent per-edge contributions,
\begin{equation}
    \mathcal{L}(S) = c - \sum_{e \in S} w_e ,
\end{equation}
in which case the best circuit is the $B$ edges with the largest $w_e$, whatever context they were evaluated in. Suppose that this holds. A mutation $m$ that swaps edge $e$ out for edge $f$ then has the same effect in every circuit, $\delta_m(S) = w_f - w_e$. Since search accepts $m$ only if it lowers the loss in the current circuit $S_{k-1}$, every accepted mutation would satisfy
\begin{equation}
    \delta_m(S_0) = \delta_m(S_{k-1}) > 0 .\label{eq:additive-prediction}
\end{equation}
To show that a ranking computed this way is not reliable, we need to find accepted mutations that violate Eq.~\eqref{eq:additive-prediction}, where mutations have different effect, either in magnitude or, more strongly in sign, if they are applied to a different circuit. A mutation with $\delta_m(S_0) < 0$ is an example of a mutation that is helpful during search, but hurts if it is applied to the warm start. We test this by replaying the mutations along AES trajectories outside of their original context.

Consider two consecutive accepted mutations, $a$ followed by $b$, taking circuit $S \to a(S) \to b(a(S))$. Whenever $a$ and $b$ act on disjoint edges, we can reverse their order and compare $b$'s effect in its original context, $\delta_b(a(S))$, against its effect before $a$, $\delta_b(S)$. Any discrepancy measures their pairwise epistasis, $\varepsilon_{ba}(S) = \delta_b(a(S)) - \delta_b(S)$.\footnote{Because non-overlapping mutations commute, $b(a(S)) = a(b(S))$, so $\varepsilon_{ba}(S) = \varepsilon_{ab}(S)$ regardless of which mutation is replayed.} We measure epistasis at two horizons. First, between consecutive mutations, as above, which tells us how smooth the landscape is locally. Second, between the warm start and the circuit in which search accepted each mutation: for the $k$-th accepted mutation $m$, we compare $\delta_m(S_0)$ with $\delta_m(S_{k-1})$. This replay asks whether the mutations AES finds would have looked useful at the start (Figure~\ref{fig:epistasis}).

\paragraph{Consecutive mutations are nearly additive.}
Across all 463 non-overlapping consecutive pairs in the three runs, replaying $b$ before $a$ closely tracks its accepted effect (Spearman $\rho = 0.92$, 95\% CI $0.89$--$0.95$). We do, however, observe infrequent sign epistasis (Figure~\ref{fig:epistasis}a). In 50 pairs (11\%), $b$ is destructive if it is applied before $a$. These reversals are small and together account for only 1.6\% of the loss reduction. This means the fitness landscape is (mostly) locally smooth.

\paragraph{Effects drift over the entire search.}
Replaying accepted mutations directly on the warm start $S_0$ reveals a sharply different regime (Figure~\ref{fig:epistasis}b). Of the 486 mutations accepted across the three runs, 167 can be applied to the warm start (most of the remaining 319 swap edges that earlier mutations had already added or removed). These mutations are responsible for half of the total loss reduction. Of these 167 mutations, only 60 (36\%) are close to their original effect. Another 63 mutations change by more than a factor of two. Crucially, 44 (26\%) mutations reverse the original effect. In other words, about a quarter of beneficial mutations are harmful if we apply them to the warm start circuit.

Epistasis also grows systematically with mutational distance $d$, the number of prior mutations separating $S_{k-1}$ from $S_0$ (Figure~\ref{fig:epistasis}c). The rank correlation $\gamma(d)$ between $\delta_m(S_0)$ and $\delta_m(S_{k-1})$ starts at $0.95$ within the first 15 accepted mutations, then drops steeply to $0.1$--$0.4$ at larger distances ($\gamma = 0.28$ for $d > 60$).

\paragraph{Why attribution is insufficient.}
Both parts of Eq.~\eqref{eq:additive-prediction} fail. The 44 sign-epistatic mutations, 24 of them by more than two standard errors, have $\delta_m(S_0) < 0$. Search would have never accepted those mutations under an additive assumption. Once search has moved more than about 15 mutations from the start, $\gamma(d)$ falls far below 1. Edges therefore do not have context-free values. Because $\delta_m(S_0)$ is computed rather than estimated, this is a property of the landscape, not a limitation of approximations made from attribution. Any score measured once, whether in the full model or in the warm start, assigns each edge a single value, while its actual value changes with changing context. Search does not need context-free values. AES scores each candidate in the circuit as it stands, where consecutive mutations are nearly additive ($\rho = 0.92$), so a greedy step is locally effective.

This dependence on prior mutations poses a puzzle for circuits discovered through local search. If each run follows its own contingent chain of mutations, independent runs might be expected to diverge into unrelated regions of circuit space. Yet independent runs share 73--80\% of their edges, and every run independently finds the same 25 edges that are absent from the warm start (Section~\ref{sec:circuit-diversity}). Next, we map the global geometry of the landscape to see where these trajectories converge.

\subsection{Global geometry of the fitness landscape}
\label{sec:landscape}

\begin{figure}[h]
    \centering
    \includegraphics[width=0.5\linewidth]{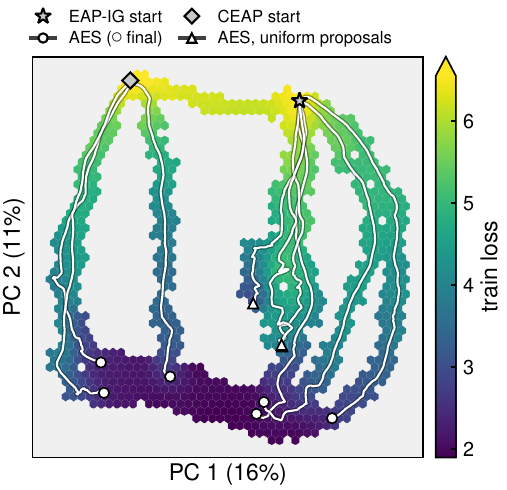}
    \caption{\textbf{Searches that start from two different attribution methods descend into the same low-loss region.} Qwen-2.5, IOI, 0.1\% budget. Every circuit scored during search, including rejected proposals, is projected onto the first two principal components of the edge sets and binned into hexagons colored by the mean training loss of their circuits (smoothed); grey areas were never sampled. Distances in this projection preserve the rank order of true distances between edge sets (Spearman $r=0.86$). Lines show AES trajectories, three seeds each, from the EAP-IG (star) and CEAP (diamond) warm starts; circles mark their final circuits. Triangles mark the final circuits of searches from the EAP-IG start with uniform rather than attribution-weighted proposals.}
    \label{fig:landscape}
\end{figure}

In Section~\ref{sec:epistasis} we measure the epistatic effects along a single trajectory; we now ask what the landscape looks like across different trajectories and from different start and end points. Figure~\ref{fig:landscape} maps every circuit scored by searches from two attribution warm starts, EAP-IG and CEAP.

\paragraph{Random circuits sit on a flat plane.}
AES cannot optimize random circuits. We ran attribution-free AES, with random starting circuits and uniform proposals, three times for the same 800 generations. Across all outcomes, faithfulness stays at zero throughout (0.0001--0.005 at the start and at the end), the same as the empty circuit. At this budget, almost every circuit near a random one is as uninformative as the empty circuit, so local search has no gradient to follow.

\paragraph{Attribution starts on a slope.}
The two attribution starts are far from this flat plane. Both have a training loss of about 6.6, against 10.3 for the empty circuit, although they disagree on 45\% of their edges (Jaccard distance 0.45). From both, every search descends steadily, lowering the loss by 4.1--4.7 over 800 generations and ending at 1.92--2.45 (Figure~\ref{fig:landscape}). Attribution, in other words, places search on a slope where improving mutations are possible.

\paragraph{Different starts lead to the same region.}
Remarkably, six AES searches (three from each starting point) end in the same low-loss region of the landscape. Each run replaces 38--48\% of its starting edges (Jaccard distance 0.56--0.64 from its own start). They also find common edges along the search: all six finals share the same 15 attention heads (14 of them already in the EAP-IG start), although the 63 edges common to all six recover only 60\% of their improvement over the empty circuit.
Different starts thus lead search to a similar destination.

\paragraph{Faithful circuits are connected by near-neutral paths.}
We now explore the geometry of the common basin where all attribution circuits descend. For each pair of finals $A$ and $B$, we construct a shortest mutational path, such that every mutation moves the circuit toward $B$ with minimum number of steps (25--55). For every one of the 15 pairs, at least one direction ($A \to B$ or $B \to A$) never rises more than 0.014 above the worse endpoint, which is within two standard errors of prompt noise. The same mutations in random order climb 0.09--0.91 above the worse endpoint (median per pair). The finals are therefore connected along specific routes. We find that the basin floor is a network of narrow, near-neutral paths rather than a broad plateau on which any order of mutations is sufficient. We discuss these paths further in Appendix~\ref{app:paths}.

\section{Conclusion}
\label{sec:conclusion}

In this paper, we present an evolutionary framework for finding LLM circuits. We introduced attribution-guided evolutionary search (AES), a local search algorithm that refines attribution-derived circuits through simple edge swaps. We show that the underlying fitness landscape is surprisingly structured to allow for improving mutations to find more faithful circuits. Across nine model--task pairs from MIB, AES achieves the lowest circuit--model distance of the methods we compare, with the largest gains at small budgets, where attribution is weakest. AES circuits transfer to unseen templates and name orders, and repeated searches return distinct but comparably faithful circuits.

Informed by tools from evolutionary biology, we examine why local search succeeds and explore the global fitness landscape geometry. In our analysis, we discovered that local search can take small improving steps because the landscape is mostly smooth for small mutational distance. Over long distances, however, mutations are highly epistatic. A mutation that improves a circuit late in search can worsen it at the start. Because of this epistasis, a ranking of edges computed once, in a fixed context, is not guaranteed to find a faithful circuit. Zooming out, attribution methods help by putting circuits on a slope that can be greedily navigated by AES. Remarkably, searches that start from different circuits constructed by different attribution methods descend into a common basin. Here, all final circuits can be connected by near-neutral paths.

The evolutionary framework helps us resolve an important tension in mechanistic interpretability. Previous scholarship has focused on the problem that there may be many circuits for a task. We show that these circuits are not entirely unrelated, but instead they are meaningfully organized in a fitness landscape. Taken together, this helps circuit discovery find a new lens of exploration and analysis.

But what is in the basin? All six final circuits share the same 15 attention heads. Are these heads the mechanism? Not quite. Attribution already recovers these heads, and the 63 edges common to all six final circuits recover only 60\% of the final circuits' improvement over the empty circuit. So which of these faithful circuits, if any, is the mechanism?

\section{Future Work \& Limitations}
\label{sec:limitations}
The shared core suggests that the basin is degenerate, in the biological sense, where structurally different circuits, built on the same heads, perform the same function \citep{edelman2001degeneracy}. If so, the mechanism may be better defined as a collection of related circuits than as any individual circuit. Pairs of edges with strong epistasis may likewise mark functional groups that should be interpreted together rather than edge by edge.

This work also opens new questions for exploration. AES is a proof of concept. Each search evaluates thousands of whole circuits, which is far more expensive than attribution, especially for larger models. The landscape structure we measured could make search cheaper, for example through proposals that favor the slope, or through recombination of circuits from independent runs. Independent runs are also useful in their own right. Like diverse strains, they find distinct solutions, and comparing the basins of different tasks may reveal the components that are shared across tasks. Our view of the landscape is also biased by our search. We only map the neighborhood of attribution and search trajectories. We cannot rule out that other basins may exist, far from current attribution methods. Finally, we search over edges between attention heads and MLPs. At a finer granularity, such as neurons or sparse features, the landscape is much larger, and whether it keeps the same structure is an open question.

Our work also has several limitations. AES optimizes faithfulness under the counterfactual used during search. Under an unseen counterfactual (ABC), every method we compare loses most of its faithfulness, and AES keeps an advantage only at the smallest budgets.
The paths between final circuits pass through circuits fitter than both endpoints (Appendix~\ref{app:paths}), so AES does not reach the bottom of the basin within 800 generations. The most important limitation is cost: AES is far more expensive than attribution methods. We hope that this work serves as a starting point to explore new, more efficient algorithms to find more faithful circuits.

\section*{Acknowledgments}
Our team acknowledges support from the Alfred P. Sloan Foundation (Grant \#G-2024-22498) and the National Science Foundation (Grant \#2242829). We would also like to thank Laurent Hébert-Dufresne and Kameron Bielawski for their thoughtful engagement during the development of this manuscript.

\bibliography{refs}

\begin{thebibliography}{48}
\providecommand{\natexlab}[1]{#1}
\providecommand{\url}[1]{\texttt{#1}}
\expandafter\ifx\csname urlstyle\endcsname\relax
  \providecommand{\doi}[1]{doi: #1}\else
  \providecommand{\doi}{doi: \begingroup \urlstyle{rm}\Url}\fi

\bibitem[Ameisen et~al.(2025)Ameisen, Lindsey, Pearce, Gurnee, Turner,
  et~al.]{ameisen2025circuit}
Emmanuel Ameisen, Jack Lindsey, Adam Pearce, Wes Gurnee, Nicholas~L. Turner,
  et~al.
\newblock Circuit tracing: Revealing computational graphs in language models,
  2025.
\newblock URL
  \url{https://transformer-circuits.pub/2025/attribution-graphs/methods.html}.
\newblock Transformer Circuits Thread.

\bibitem[Arora et~al.(2026)Arora, Acharya, Hu, Zhang, Goodman, Jurafsky, and
  Potts]{arora2026matryoshka}
Aryaman Arora, Kirill Acharya, Nathan Hu, Yanzhe Zhang, Noah Goodman, Dan
  Jurafsky, and Christopher Potts.
\newblock Matryoshka attribution: Learning to attribute language model outputs
  to representations and weights.
\newblock arXiv preprint arXiv:2609.25518, 2026.
\newblock URL \url{https://arxiv.org/abs/2609.25518}.

\bibitem[Barez et~al.(2026)Barez, Wu, Batra, Dominici, Draye, Elazar,
  Fornasiere, García, Harrasse, Harris, Hooker, Lan, Li, Maiwald, Oozeer,
  Saphra, Shafran, Simhi, Trager, Upadhyay, Yao, Zhao, Cohen, Geva, Bengio,
  Biderman, and Sajjad]{barez2026understanding}
Fazl Barez, Tung-Yu Wu, Hunar Batra, Gabriele Dominici, Florent Draye, Yanai
  Elazar, Damiano Fornasiere, Antía García, Abir Harrasse, Riley Harris, Sara
  Hooker, Michael Lan, Belinda~Z. Li, Aaron Maiwald, Narmeen~Fatimah Oozeer,
  Naomi Saphra, Or~David Shafran, Adi Simhi, Robert Trager, Shriyash~Kaustubh
  Upadhyay, Ziyu Yao, Yu~Zhao, Shay~B. Cohen, Mor Geva, Yoshua Bengio, Stella
  Biderman, and Hassan Sajjad.
\newblock Understanding ai from the inside: The state of mechanistic
  interpretability for ai safety, 2026.
\newblock URL \url{https://arxiv.org/abs/2611.08438}.

\bibitem[Bateson(1909)]{bateson1909mendel}
William Bateson.
\newblock \emph{Mendel's Principles of Heredity}.
\newblock Cambridge University Press, Cambridge, 1909.
\newblock \doi{10.5962/bhl.title.44575}.

\bibitem[Bereska \& Gavves(2024)Bereska and Gavves]{bereska2024mechanistic}
Leonard Bereska and Efstratios Gavves.
\newblock Mechanistic interpretability for ai safety -- a review.
\newblock \emph{Transactions on Machine Learning Research}, 2024.
\newblock \doi{10.48550/ARXIV.2404.14082}.
\newblock URL \url{https://arxiv.org/abs/2404.14082}.

\bibitem[Bhaskar et~al.(2024)Bhaskar, Wettig, Friedman, and
  Chen]{bhaskar2024edgepruning}
Adithya Bhaskar, Alexander Wettig, Dan Friedman, and Danqi Chen.
\newblock Finding transformer circuits with edge pruning.
\newblock In \emph{Advances in Neural Information Processing Systems
  (NeurIPS)}, 2024.
\newblock URL \url{https://arxiv.org/abs/2406.16778}.

\bibitem[Breiman(2001)]{breiman2001statistical}
Leo Breiman.
\newblock Statistical modeling: The two cultures (with comments and a rejoinder
  by the author).
\newblock \emph{Statistical Science}, 16\penalty0 (3):\penalty0 199--231, 2001.
\newblock ISSN 2168-8745.
\newblock \doi{10.1214/ss/1009213726}.
\newblock URL \url{http://dx.doi.org/10.1214/ss/1009213726}.

\bibitem[Bridgham et~al.(2009)Bridgham, Ortlund, and
  Thornton]{bridgham2009epistatic}
Jamie~T. Bridgham, Eric~A. Ortlund, and Joseph~W. Thornton.
\newblock An epistatic ratchet constrains the direction of glucocorticoid
  receptor evolution.
\newblock \emph{Nature}, 461\penalty0 (7263):\penalty0 515--519, 2009.
\newblock ISSN 1476-4687.
\newblock \doi{10.1038/nature08249}.
\newblock URL \url{http://dx.doi.org/10.1038/nature08249}.

\bibitem[Clark et~al.(2018)Clark, Cowhey, Etzioni, Khot, Sabharwal, Schoenick,
  and Tafjord]{clark2018think}
Peter Clark, Isaac Cowhey, Oren Etzioni, Tushar Khot, Ashish Sabharwal, Carissa
  Schoenick, and Oyvind Tafjord.
\newblock Think you have solved question answering? try arc, the ai2 reasoning
  challenge, 2018.
\newblock URL \url{https://arxiv.org/abs/1803.05457}.

\bibitem[Conmy et~al.(2023)Conmy, Mavor-Parker, Lynch, Heimersheim, and
  Garriga-Alonso]{conmy2023acdc}
Arthur Conmy, Augustine~N. Mavor-Parker, Aengus Lynch, Stefan Heimersheim, and
  Adri{\`a} Garriga-Alonso.
\newblock Towards automated circuit discovery for mechanistic interpretability.
\newblock In \emph{Advances in Neural Information Processing Systems
  (NeurIPS)}, 2023.
\newblock URL \url{https://arxiv.org/abs/2304.14997}.

\bibitem[de~Visser \& Krug(2014)de~Visser and Krug]{devisser2014empirical}
J.~Arjan~G.M. de~Visser and Joachim Krug.
\newblock Empirical fitness landscapes and the predictability of evolution.
\newblock \emph{Nature Reviews Genetics}, 15\penalty0 (7):\penalty0 480--490,
  2014.
\newblock ISSN 1471-0064.
\newblock \doi{10.1038/nrg3744}.
\newblock URL \url{http://dx.doi.org/10.1038/nrg3744}.

\bibitem[Domingo et~al.(2019)Domingo, Baeza-Centurion, and
  Lehner]{domingo2019causes}
J{\'u}lia Domingo, Pablo Baeza-Centurion, and Ben Lehner.
\newblock The causes and consequences of genetic interactions {(Epistasis)}.
\newblock \emph{Annual Review of Genomics and Human Genetics}, 20\penalty0
  (1):\penalty0 433--460, 2019.
\newblock \doi{10.1146/annurev-genom-083118-014857}.
\newblock URL \url{https://doi.org/10.1146/annurev-genom-083118-014857}.

\bibitem[Edelman \& Gally(2001)Edelman and Gally]{edelman2001degeneracy}
Gerald~M. Edelman and Joseph~A. Gally.
\newblock Degeneracy and complexity in biological systems.
\newblock \emph{Proceedings of the National Academy of Sciences}, 98\penalty0
  (24):\penalty0 13763--13768, 2001.
\newblock ISSN 1091-6490.
\newblock \doi{10.1073/pnas.231499798}.
\newblock URL \url{http://dx.doi.org/10.1073/pnas.231499798}.

\bibitem[Eiben \& Smith(2015)Eiben and Smith]{eiben2015introduction}
A.E. Eiben and J.E. Smith.
\newblock \emph{Introduction to Evolutionary Computing}.
\newblock Springer Berlin Heidelberg, 2015.
\newblock ISBN 9783662448748.
\newblock \doi{10.1007/978-3-662-44874-8}.
\newblock URL \url{http://dx.doi.org/10.1007/978-3-662-44874-8}.

\bibitem[Grattafiori et~al.(2024)Grattafiori, Dubey, Jauhri, Pandey, Kadian,
  Al-Dahle, Letman, Mathur, Schelten, Vaughan, et~al.]{grattafiori2024llama}
Aaron Grattafiori, Abhimanyu Dubey, Abhinav Jauhri, Abhinav Pandey, Abhishek
  Kadian, Ahmad Al-Dahle, Aiesha Letman, Akhil Mathur, Alan Schelten, Alex
  Vaughan, et~al.
\newblock The llama 3 herd of models, 2024.
\newblock URL \url{https://arxiv.org/abs/2407.21783}.

\bibitem[Hanna et~al.(2024)Hanna, Pezzelle, and Belinkov]{hanna2024faith}
Michael Hanna, Sandro Pezzelle, and Yonatan Belinkov.
\newblock Have faith in faithfulness: Going beyond circuit overlap when finding
  model mechanisms.
\newblock In \emph{Conference on Language Modeling (COLM)}, 2024.
\newblock URL \url{https://arxiv.org/abs/2403.17806}.

\bibitem[Kram{\'a}r et~al.(2024)Kram{\'a}r, Lieberum, Shah, and
  Nanda]{kramar2024atp}
J{\'a}nos Kram{\'a}r, Tom Lieberum, Rohin Shah, and Neel Nanda.
\newblock {AtP:} an efficient and scalable method for localizing {LLM}
  behaviour to components.
\newblock arXiv preprint arXiv:2403.00745, 2024.
\newblock URL \url{https://arxiv.org/abs/2403.00745}.

\bibitem[Marks et~al.(2024)Marks, Rager, Michaud, Belinkov, Bau, and
  Mueller]{marks2024sparse}
Samuel Marks, Can Rager, Eric~J. Michaud, Yonatan Belinkov, David Bau, and
  Aaron Mueller.
\newblock Sparse feature circuits: Discovering and editing interpretable causal
  graphs in language models.
\newblock In \emph{International Conference on Learning Representations}, 2024.
\newblock URL \url{https://arxiv.org/abs/2403.19647}.
\newblock International Conference on Learning Representations, 2025.

\bibitem[McGrath et~al.(2023)McGrath, Rahtz, Kramar, Mikulik, and
  Legg]{mcgrath2023hydra}
Thomas McGrath, Matthew Rahtz, Janos Kramar, Vladimir Mikulik, and Shane Legg.
\newblock The hydra effect: Emergent self-repair in language model
  computations.
\newblock arXiv preprint arXiv:2307.15771, 2023.
\newblock URL \url{https://arxiv.org/abs/2307.15771}.

\bibitem[M{\'e}loux et~al.(2025)M{\'e}loux, Maniu, Portet, and
  Peyrard]{meloux2025everything}
Maxime M{\'e}loux, Silviu Maniu, Fran{\c{c}}ois Portet, and Maxime Peyrard.
\newblock Everything, everywhere, all at once: Is mechanistic interpretability
  identifiable?
\newblock In \emph{International Conference on Learning Representations}, 2025.
\newblock URL \url{https://arxiv.org/abs/2502.20914}.
\newblock The Thirteenth International Conference on Learning Representations
  (ICLR 2025).

\bibitem[Miller et~al.(2024)Miller, Chughtai, and
  Saunders]{miller2024transformer}
Joseph Miller, Bilal Chughtai, and William Saunders.
\newblock Transformer circuit faithfulness metrics are not robust.
\newblock arXiv preprint arXiv:2407.08734, 2024.
\newblock URL \url{https://arxiv.org/abs/2407.08734}.

\bibitem[Mueller et~al.(2025)Mueller, Geiger, Wiegreffe, Arad, Arcuschin,
  Belfki, Chan, Fiotto-Kaufman, Haklay, Hanna, Huang, Gupta, Nikankin, Orgad,
  Prakash, Reusch, Sankaranarayanan, Shao, Stolfo, Tutek, Zur, Bau, and
  Belinkov]{mueller2025mib}
Aaron Mueller, Atticus Geiger, Sarah Wiegreffe, Dana Arad, Iv{\'a}n Arcuschin,
  Adam Belfki, Yik~Siu Chan, Jaden Fiotto-Kaufman, Tal Haklay, Michael Hanna,
  Jing Huang, Rohan Gupta, Yaniv Nikankin, Hadas Orgad, Nikhil Prakash, Anja
  Reusch, Aruna Sankaranarayanan, Shun Shao, Alessandro Stolfo, Martin Tutek,
  Amir Zur, David Bau, and Yonatan Belinkov.
\newblock {MIB:} a mechanistic interpretability benchmark.
\newblock In \emph{International Conference on Machine Learning}, 2025.
\newblock URL \url{https://arxiv.org/abs/2504.13151}.

\bibitem[Nanda(2023)]{nanda2023attribution}
Neel Nanda.
\newblock Attribution patching: Activation patching at industrial scale.
\newblock Blog post, 2023.
\newblock URL
  \url{https://www.neelnanda.io/mechanistic-interpretability/attribution-patching}.

\bibitem[Nikankin et~al.(2025)Nikankin, Reusch, Mueller, and
  Belinkov]{nikankin2025arithmetic}
Yaniv Nikankin, Anja Reusch, Aaron Mueller, and Yonatan Belinkov.
\newblock Arithmetic without algorithms: Language models solve math with a bag
  of heuristics.
\newblock In \emph{International Conference on Learning Representations}, 2025.
\newblock \doi{10.48550/ARXIV.2410.21272}.
\newblock URL \url{https://arxiv.org/abs/2410.21272}.

\bibitem[Phillips(2008)]{phillips2008epistasis}
Patrick~C. Phillips.
\newblock Epistasis --- the essential role of gene interactions in the
  structure and evolution of genetic systems.
\newblock \emph{Nature Reviews Genetics}, 9\penalty0 (11):\penalty0 855--867,
  2008.
\newblock \doi{10.1038/nrg2452}.
\newblock URL \url{https://doi.org/10.1038/nrg2452}.

\bibitem[Poelwijk et~al.(2011)Poelwijk, T{\u{a}}nase-Nicola, Kiviet, and
  Tans]{poelwijk2011reciprocal}
Frank~J. Poelwijk, Sorin T{\u{a}}nase-Nicola, Daniel~J. Kiviet, and Sander~J.
  Tans.
\newblock Reciprocal sign epistasis is a necessary condition for multi-peaked
  fitness landscapes.
\newblock \emph{Journal of Theoretical Biology}, 272\penalty0 (1):\penalty0
  141--144, 2011.
\newblock \doi{10.1016/j.jtbi.2010.12.015}.

\bibitem[{Qwen Team} et~al.(2024){Qwen Team}, Yang, Yang, Zhang, Hui, Zheng,
  Yu, Li, Liu, Huang, Wei, Lin, Yang, Tu, Zhang, Yang, Yang, Zhou, Lin, Dang,
  Lu, Bao, Yang, Yu, Li, Xue, Zhang, Zhu, Men, Lin, Li, Tang, Xia, Ren, Ren,
  Fan, Su, Zhang, Wan, Liu, Cui, Zhang, and Qiu]{qwen2024qwen}
{Qwen Team}, An~Yang, Baosong Yang, Beichen Zhang, Binyuan Hui, Bo~Zheng, Bowen
  Yu, Chengyuan Li, Dayiheng Liu, Fei Huang, Haoran Wei, Huan Lin, Jian Yang,
  Jianhong Tu, Jianwei Zhang, Jianxin Yang, Jiaxi Yang, Jingren Zhou, Junyang
  Lin, Kai Dang, Keming Lu, Keqin Bao, Kexin Yang, Le~Yu, Mei Li, Mingfeng Xue,
  Pei Zhang, Qin Zhu, Rui Men, Runji Lin, Tianhao Li, Tianyi Tang, Tingyu Xia,
  Xingzhang Ren, Xuancheng Ren, Yang Fan, Yang Su, Yichang Zhang, Yu~Wan,
  Yuqiong Liu, Zeyu Cui, Zhenru Zhang, and Zihan Qiu.
\newblock Qwen2.5 technical report, 2024.
\newblock URL \url{https://arxiv.org/abs/2412.15115}.

\bibitem[Radford et~al.(2019)Radford, Wu, Child, Luan, Amodei, and
  Sutskever]{radford2019gpt2}
Alec Radford, Jeffrey Wu, Rewon Child, David Luan, Dario Amodei, and Ilya
  Sutskever.
\newblock Language models are unsupervised multitask learners.
\newblock Technical report, OpenAI, 2019.
\newblock URL
  \url{https://cdn.openai.com/better-language-models/language_models_are_unsupervised_multitask_learners.pdf}.

\bibitem[Rai et~al.(2026)Rai, Geva, and Yao]{rai2026data}
Daking Rai, Mor Geva, and Ziyu Yao.
\newblock Data-driven circuit discovery for interpretability of language
  models, 2026.
\newblock URL \url{https://arxiv.org/abs/2605.09129}.

\bibitem[Rushing \& Nanda(2024)Rushing and Nanda]{rushing2024explorations}
Cody Rushing and Neel Nanda.
\newblock Explorations of {Self-Repair} in language models.
\newblock In \emph{International Conference on Machine Learning}, 2024.
\newblock URL \url{https://arxiv.org/abs/2402.15390}.
\newblock Proceedings of the 41st International Conference on Machine Learning,
  PMLR 235:42836-42855, 2024.

\bibitem[Schuster et~al.(1994)Schuster, Fontana, Stadler, and
  Hofacker]{schuster1994sequences}
Peter Schuster, Walter Fontana, Peter~F. Stadler, and Ivo~L. Hofacker.
\newblock From sequences to shapes and back: a case study in rna secondary
  structures.
\newblock \emph{Proceedings of the Royal Society of London. Series B:
  Biological Sciences}, 255\penalty0 (1344):\penalty0 279--284, 1994.
\newblock ISSN 1471-2954.
\newblock \doi{10.1098/rspb.1994.0040}.
\newblock URL \url{http://dx.doi.org/10.1098/rspb.1994.0040}.

\bibitem[Shah et~al.(2015)Shah, McCandlish, and Plotkin]{shah2015contingency}
Premal Shah, David~M. McCandlish, and Joshua~B. Plotkin.
\newblock Contingency and entrenchment in protein evolution under purifying
  selection.
\newblock \emph{Proceedings of the National Academy of Sciences}, 112\penalty0
  (25), 2015.
\newblock ISSN 1091-6490.
\newblock \doi{10.1073/pnas.1412933112}.
\newblock URL \url{http://dx.doi.org/10.1073/pnas.1412933112}.

\bibitem[Sharkey et~al.(2025)Sharkey, Chughtai, Batson, Lindsey, Wu, Bushnaq,
  Goldowsky-Dill, Heimersheim, Ortega, Bloom, Biderman, Garriga-Alonso, Conmy,
  Nanda, Rumbelow, Wattenberg, Schoots, Miller, Michaud, Casper, Tegmark,
  Saunders, Bau, Todd, Geiger, Geva, Hoogland, Murfet, and
  McGrath]{sharkey2025open}
Lee Sharkey, Bilal Chughtai, Joshua Batson, Jack Lindsey, Jeff Wu, Lucius
  Bushnaq, Nicholas Goldowsky-Dill, Stefan Heimersheim, Alejandro Ortega,
  Joseph Bloom, Stella Biderman, Adria Garriga-Alonso, Arthur Conmy, Neel
  Nanda, Jessica Rumbelow, Martin Wattenberg, Nandi Schoots, Joseph Miller,
  Eric~J. Michaud, Stephen Casper, Max Tegmark, William Saunders, David Bau,
  Eric Todd, Atticus Geiger, Mor Geva, Jesse Hoogland, Daniel Murfet, and Tom
  McGrath.
\newblock Open problems in mechanistic interpretability, 2025.
\newblock URL \url{https://arxiv.org/abs/2501.16496}.

\bibitem[Sieberling et~al.(2025)Sieberling, Kuznedelev, Kurtic, and
  Alistarh]{sieberling2025evopress}
Oliver Sieberling, Denis Kuznedelev, Eldar Kurtic, and Dan Alistarh.
\newblock Evopress: Accurate dynamic model compression via evolutionary search.
\newblock In \emph{Proceedings of the International Conference on Machine
  Learning}, 2025.
\newblock \doi{10.48550/ARXIV.2410.14649}.
\newblock URL \url{https://arxiv.org/abs/2410.14649}.

\bibitem[Stadler(2002)]{stadler2002fitness}
Peter~F. Stadler.
\newblock \emph{Fitness landscapes}, pp.\  183--204.
\newblock Springer Berlin Heidelberg, 2002.
\newblock ISBN 9783540431886.
\newblock \doi{10.1007/3-540-45692-9_10}.
\newblock URL \url{http://dx.doi.org/10.1007/3-540-45692-9_10}.

\bibitem[Starr \& Thornton(2016)Starr and Thornton]{starr2016epistasis}
Tyler~N. Starr and Joseph~W. Thornton.
\newblock Epistasis in protein evolution.
\newblock \emph{Protein Science}, 25\penalty0 (7):\penalty0 1204--1218, 2016.
\newblock \doi{10.1002/pro.2897}.
\newblock URL \url{https://doi.org/10.1002/pro.2897}.

\bibitem[Stolfo et~al.(2023)Stolfo, Belinkov, and
  Sachan]{stolfo2023mechanistic}
Alessandro Stolfo, Yonatan Belinkov, and Mrinmaya Sachan.
\newblock A mechanistic interpretation of arithmetic reasoning in language
  models using causal mediation analysis.
\newblock In \emph{Proceedings of the Conference on Empirical Methods in
  Natural Language Processing}, 2023.
\newblock \doi{10.48550/ARXIV.2305.15054}.
\newblock URL \url{https://arxiv.org/abs/2305.15054}.

\bibitem[Syed et~al.(2023)Syed, Rager, and Conmy]{syed2023eap}
Aaquib Syed, Can Rager, and Arthur Conmy.
\newblock Attribution patching outperforms automated circuit discovery.
\newblock In \emph{BlackboxNLP Workshop on Analyzing and Interpreting Neural
  Networks for NLP}, 2023.
\newblock URL \url{https://arxiv.org/abs/2310.10348}.

\bibitem[Tower(2026)]{tower2026epistatic}
Elliot Tower.
\newblock Epistatic circuits: Exhaustive interaction decomposition of
  transformer circuits.
\newblock Zenodo preprint, 2026.
\newblock URL \url{https://doi.org/10.5281/zenodo.21913332}.

\bibitem[Vaidyanathan et~al.(2026{\natexlab{a}})Vaidyanathan, Arbour, Mueller,
  Niekum, and Jensen]{vaidyanathan2026curse}
Sankaran Vaidyanathan, David Arbour, Aaron Mueller, Scott Niekum, and David
  Jensen.
\newblock The curse of multiple mediators: Hidden interaction effects in
  activation patching.
\newblock arXiv preprint arXiv:2606.27510, 2026{\natexlab{a}}.
\newblock URL \url{https://arxiv.org/abs/2606.27510}.

\bibitem[Vaidyanathan et~al.(2026{\natexlab{b}})Vaidyanathan, Urbaniak,
  Bunnapradist, Naim, and Waxman]{vaidyanathan2026slaying}
Sankaran Vaidyanathan, Rafal Urbaniak, Emily Bunnapradist, Michelangelo Naim,
  and Daniel Waxman.
\newblock Slaying the hydra: {Interaction-Aware} circuit discovery in language
  models.
\newblock arXiv preprint arXiv:2610.04017, 2026{\natexlab{b}}.
\newblock URL \url{https://arxiv.org/abs/2610.04017}.

\bibitem[Wagner(2008)]{wagner2008robustness}
Andreas Wagner.
\newblock Robustness and evolvability: a paradox resolved.
\newblock \emph{Proceedings of the Royal Society B: Biological Sciences},
  275\penalty0 (1630):\penalty0 91--100, January 2008.
\newblock \doi{10.1098/rspb.2007.1137}.

\bibitem[Wang et~al.(2022)Wang, Variengien, Conmy, Shlegeris, and
  Steinhardt]{wang2022ioi}
Kevin Wang, Alexandre Variengien, Arthur Conmy, Buck Shlegeris, and Jacob
  Steinhardt.
\newblock Interpretability in the wild: a circuit for indirect object
  identification in {GPT-2} small.
\newblock In \emph{International Conference on Learning Representations
  (ICLR)}, 2022.
\newblock URL \url{https://arxiv.org/abs/2211.00593}.

\bibitem[Weinreich et~al.(2005)Weinreich, Watson, and
  Chao]{weinreich2005perspective}
Daniel~M. Weinreich, Richard~A. Watson, and Lin Chao.
\newblock Perspective: Sign epistasis and genetic constraint on evolutionary
  trajectories.
\newblock \emph{Evolution}, 59\penalty0 (6):\penalty0 1165--1174, 2005.
\newblock \doi{10.1554/04-272}.
\newblock URL \url{https://doi.org/10.1554/04-272}.

\bibitem[Wiegreffe et~al.(2025)Wiegreffe, Tafjord, Belinkov, Hajishirzi, and
  Sabharwal]{wiegreffe2025answer}
Sarah Wiegreffe, Oyvind Tafjord, Yonatan Belinkov, Hannaneh Hajishirzi, and
  Ashish Sabharwal.
\newblock Answer, assemble, ace: Understanding how lms answer multiple choice
  questions.
\newblock In \emph{International Conference on Learning Representations}, 2025.
\newblock \doi{10.48550/ARXIV.2407.15018}.
\newblock URL \url{https://arxiv.org/abs/2407.15018}.

\bibitem[Wright(1932)]{wright1932roles}
Sewall Wright.
\newblock The roles of mutation, inbreeding, crossbreeding and selection in
  evolution.
\newblock In \emph{Proceedings of the Sixth International Congress of
  Genetics}, volume~1, pp.\  356--366, 1932.

\bibitem[Wu et~al.(2026)Wu, Tonin, and Cevher]{ceap2026}
Frank~Zhengqing Wu, Francesco Tonin, and Volkan Cevher.
\newblock Demystifying variance in circuit discovery of {LLMs}.
\newblock arXiv preprint arXiv:2606.16920, 2026.
\newblock URL \url{https://arxiv.org/abs/2606.16920}.

\bibitem[Zhang \& Nanda(2023)Zhang and Nanda]{zhang2023towards}
Fred Zhang and Neel Nanda.
\newblock Towards best practices of activation patching in language models:
  Metrics and methods.
\newblock In \emph{International Conference on Learning Representations}, 2023.
\newblock URL \url{https://arxiv.org/abs/2309.16042}.

\end{thebibliography}
\bibliographystyle{colm2026_conference}

\appendix

\section{AES implementation}
\label{app:aes}

\paragraph{Search strategy.}
AES is an elitist $(1+\lambda)$ evolutionary search over binary edge masks. The current parent circuit is replaced only when a child is strictly better. AES is therefore a greedy local search and does not drift across circuits of equal loss. This is relevant for our subsequent work in analyzing the fitness landscape.

\paragraph{Mutation operator.}
Let $R_{\mathrm{in}} \subseteq V$ denote the set of nodes reachable from the input through edges in $S$, and $R_{\mathrm{out}} \subseteq V$ the set of nodes from which the output logits are reachable through edges in $S$. A node lies on an input-to-logits path if and only if it belongs to $R_{\mathrm{in}}\cap R_{\mathrm{out}}$. Algorithm~\ref{alg:mutate} defines a single mutation. We mutate each parent $\lambda$ times independently. Each draw that fails (no admissible candidate edge), or would change the unpruned edge count, is discarded and redrawn. Given a nonempty candidate edge set $C$, $\textsc{Sample}(C, a, \rho)$ draws an edge $e \in C$ with probability proportional to $|a_e|$ with probability $\rho$, and uniformly from $C$ otherwise.

\begin{algorithm}[htbp]
\caption{One mutation of circuit $S$}
\label{alg:mutate}
\begin{algorithmic}[1]
\Require circuit $S \subseteq E$ with $|S|=B$ edges, attribution scores $a$, swap probability $\pi$, attribution-weighting probability $\rho$
\State compute $R_{\mathrm{in}}$ and $R_{\mathrm{out}}$ from $S$
\Repeat
    \If{$\mathrm{Uniform}(0,1) < \pi$} \Comment{swap}
        \State $e^+ \gets \textsc{Sample}\bigl(\{(u,v)\in E\setminus S : u\in R_{\mathrm{in}},\ v\in R_{\mathrm{out}}\},\, a,\, \rho\bigr)$
        \State $e^- \gets$ uniform draw from $S$
        \State $S' \gets (S\setminus\{e^-\})\cup\{e^+\}$
    \Else \Comment{route}
        \State $v \gets$ uniform draw from internal nodes in $V \setminus (R_{\mathrm{in}}\cap R_{\mathrm{out}})$
        \State $e^+_{\mathrm{in}} \gets \textsc{Sample}\bigl(\{(u,v)\in E\setminus S : u\in R_{\mathrm{in}}\},\, a,\, \rho\bigr)$
        \State $e^+_{\mathrm{out}} \gets \textsc{Sample}\bigl(\{(v,w)\in E\setminus S : w\in R_{\mathrm{out}}\},\, a,\, \rho\bigr)$
        \State $e^-_1, e^-_2 \gets$ two distinct uniform draws from $S$
        \State $S' \gets (S\setminus\{e^-_1,e^-_2\})\cup\{e^+_{\mathrm{in}},e^+_{\mathrm{out}}\}$
    \EndIf
\Until{every draw succeeded and $|S'| = B$}
\State \Return $S'$
\end{algorithmic}
\end{algorithm}

\paragraph{Pruning and caching.}
Before scoring, each candidate $S'$ is pruned using MIB's procedure, which removes all edges not lying on an input-to-logits path. As a result, every evaluated circuit has at most $B$ active edges. If a candidate is accepted, AES retains all unpruned edges, for future mutations, but drops any dangling edges during evaluation. Also, because distinct candidates frequently prune to the same active edge set, we cache $\mathcal{L}(\cdot)$ by pruned circuit within each run so that each unique circuit is evaluated only once.

\paragraph{Hyperparameters and compute.}
Table~\ref{tab:aes-hparams} summarizes the AES settings shared across models and tasks except where noted. Warm starts follow MIB's default EAP-IG \emph{top-$k$} circuit construction.

\begin{table}[htbp]
\centering
\caption{AES hyperparameters across models and tasks.}
\label{tab:aes-hparams}
\begin{tabular}{lr}
\toprule
\textbf{Hyperparameter} & \textbf{Value} \\
\midrule
Children per generation $\lambda$ & 5 \\
Generations $T$ (total proposals) & 800 (4{,}000) \\
Swap probability $\pi$ (route: $1-\pi$) & 0.7 \\
Attribution-weighted draw probability $\rho$ & 0.5 \\
Training prompts $|\mathcal{D}_{\mathrm{tr}}|$ & 1{,}000 (GPT-2 \& Qwen-2.5 IOI); 110 (MCQA); 200 (all others) \\
Warm start & EAP-IG, MIB top-$k$\\
Random seeds & 0, 1, 2 \\
\bottomrule
\end{tabular}
\end{table}

\section{AES convergence}
\label{app:results}

In this section, we report held-out test results (unless stated otherwise). Each AES fit refers to the three independent runs (seeds 0,1,2) from the same starting circuit.

\subsection{Faithfulness across budgets}
\label{app:faithfulness}

\begin{figure}[h]
    \centering
    \includegraphics[width=0.9\linewidth]{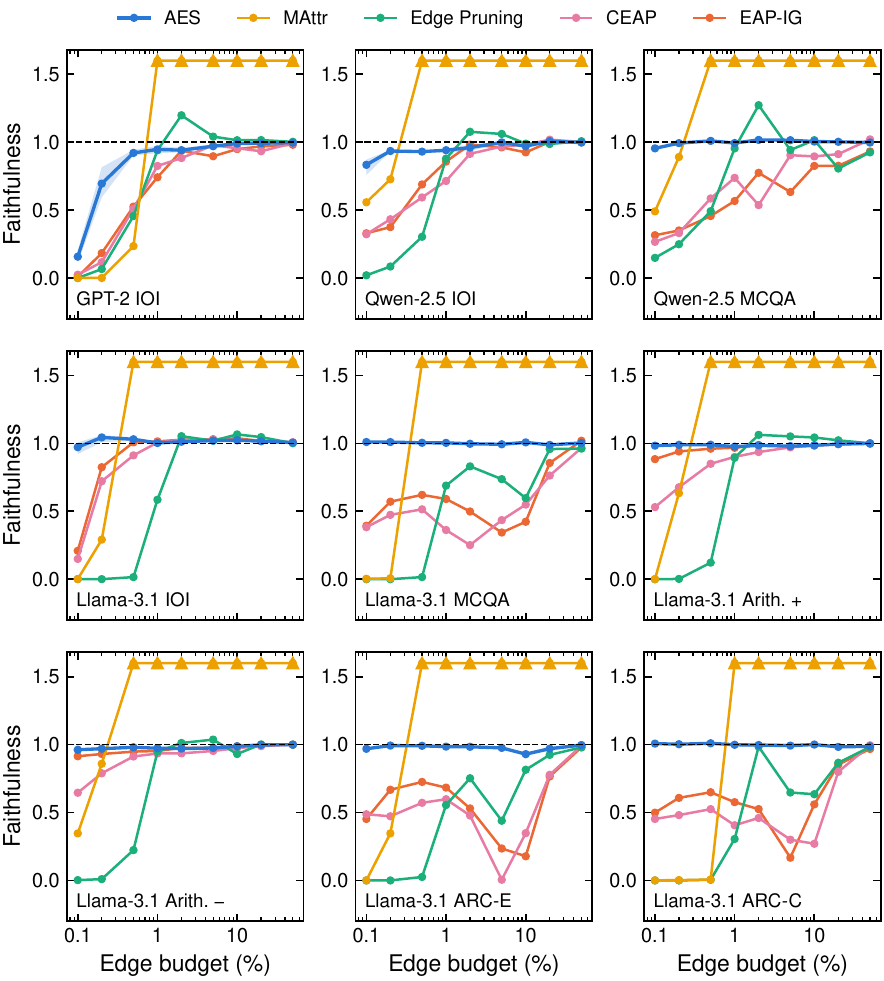}
    \caption{\textbf{Held-out faithfulness against edge budget for all nine model--task pairs.} AES shows the mean over three runs (ribbon shows minimum and maximum of all seeds). The dashed line marks the full model. MAttr values are truncated above 1.6 and are drawn at the top edge (triangles).}
    \label{fig:app-curves}
\end{figure}

Figure~\ref{fig:app-curves} shows faithfulness against budget for all nine model--task pairs. The pattern from Qwen IOI (Figure~\ref{fig:qwen_ioi}a) holds throughout, as AES stays close to the full model at every budget above 0.2\%, and its advantage is largest at small budgets. Attribution methods are least faithful on multiple-choice QA and ARC, where their faithfulness is non-monotone in the budget and stays well below 1 up to 10\% of edges. Edge Pruning recovers almost nothing below 0.5\% in most Llama pairs. MAttr exceeds the full model.

\paragraph{Circuit performance ratio.}
Table~\ref{tab:app-cpr} reports CPR, the area under the faithfulness curve \citep{mueller2025mib}. Following MIB, baseline CPR is computed from circuits selected by signed scores, and CMD from circuits selected by absolute scores. Because CPR rewards faithfulness above 1, it ranks circuits that overshoot the full model highest, so MAttr has the highest CPR in every pair, and CEAP and EAP-IG exceed 1 in most pairs. AES stays within 0.02 of 1 everywhere, which is expected since we directly minimize per-prompt loss.

\begin{table}[h]
\centering
\small
\caption{Circuit performance ratio (CPR) on MIB. Values above 1 indicate circuits that, on average over budgets, exceed the full model's logit difference.}
\label{tab:app-cpr}
\begin{tabular}{lccccccccc}
\toprule
 & \multicolumn{1}{c}{GPT-2} & \multicolumn{2}{c}{Qwen-2.5} & \multicolumn{6}{c}{Llama-3.1} \\
\cmidrule(lr){2-2}\cmidrule(lr){3-4}\cmidrule(lr){5-10}
Method & IOI & IOI & MCQA & IOI & MCQA & Arith.\ $+$ & Arith.\ $-$ & ARC-E & ARC-C \\
\midrule
EAP-IG & 1.85 & 1.60 & 1.03 & 2.07 & 1.06 & 0.97 & 1.04 & 1.42 & 1.34 \\
CEAP & 2.04 & 1.96 & 1.00 & 2.25 & 1.03 & 1.12 & 1.16 & 1.39 & 1.73 \\
MAttr & 8.87 & 4.14 & 7.27 & 8.40 & 7.99 & 5.78 & 6.94 & 9.22 & 8.97 \\
Edge Pruning & 1.00 & 1.00 & 0.93 & 1.01 & 0.92 & 1.00 & 0.99 & 0.93 & 0.91 \\
AES & 0.99 & 0.99 & 1.00 & 1.01 & 1.00 & 1.00 & 1.00 & 0.98 & 0.99 \\
\bottomrule
\end{tabular}
\end{table}

\paragraph{Circuit size.}
All methods are compared at MIB's nominal budget $\lfloor\kappa|E|\rfloor$, but pruning leaves each circuit with fewer active edges. Table~\ref{tab:app-active} lists active edges at 0.1\%. AES circuits never exceed the nominal budget but they can be larger than the warm start circuit because AES keeps every selected edge connected. With that in mind, we also note that the extra edges do not explain the gap. EAP-IG at a 0.2\% budget has 1.8--2.3$\times$ as many active edges but still falls short of AES at 0.1\% in every pair except GPT-2 IOI (0.18 vs.\ 0.16).

\begin{table}[h]
\centering
\small
\caption{Active edges after pruning at a 0.1\% budget. ``Budget'' is MIB's nominal number of edges. For AES, the range spans the three runs.}
\label{tab:app-active}
\begin{tabular}{lrrrrrr}
\toprule
Pair & Budget & EAP-IG & CEAP & Edge Pruning & MAttr & AES \\
\midrule
GPT-2 IOI & 32 & 20 & 19 & 5 & 0 & 20 \\
Qwen-2.5 IOI & 179 & 112 & 130 & 7 & 142 & 128 \\
Qwen-2.5 MCQA & 179 & 144 & 151 & 54 & 137 & 149--150 \\
Llama-3.1 IOI & 1{,}592 & 1{,}404 & 1{,}398 & 375 & 1{,}187 & 1{,}359--1{,}423 \\
Llama-3.1 MCQA & 1{,}592 & 1{,}304 & 1{,}295 & 452 & 1{,}033 & 1{,}329--1{,}348 \\
Llama-3.1 Arith.\ $+$ & 1{,}592 & 1{,}294 & 1{,}353 & 450 & 1{,}320 & 1{,}447--1{,}454 \\
Llama-3.1 Arith.\ $-$ & 1{,}592 & 1{,}327 & 1{,}356 & 812 & 1{,}436 & 1{,}422--1{,}436 \\
Llama-3.1 ARC-E & 1{,}592 & 1{,}274 & 1{,}298 & 662 & 1{,}277 & 1{,}257--1{,}348 \\
Llama-3.1 ARC-C & 1{,}592 & 1{,}288 & 1{,}304 & 604 & 512 & 1{,}336--1{,}354 \\
\bottomrule
\end{tabular}
\end{table}

\subsection{Variation across runs}
\label{app:seeds}

Table~\ref{tab:app-seeds} reports the mean and range over three AES runs generated from three different random seeds, from a fixed starting point. We see that different runs from the same circuit consistently converge to similar faithfulness. For example, faithfulness at 0.5\% and 1\% varies by at most 0.05. The largest spread is at 0.1\% on GPT-2 IOI (0.11--0.20) and Qwen IOI (0.76--0.87), where circuits are smallest and the search changes them most (Appendix~\ref{app:diversity}). Table~\ref{tab:cmd} reports the first run.

\begin{table}[h]
\centering
\small
\caption{AES across three runs: mean [min, max] of held-out faithfulness at small budgets, and of CMD.}
\label{tab:app-seeds}
\begin{tabular}{lccccc}
\toprule
Pair & Runs & Faith.\ 0.1\% & Faith.\ 0.5\% & Faith.\ 1\% & CMD \\
\midrule
GPT-2 IOI & 3 & 0.16 [0.11, 0.20] & 0.92 [0.90, 0.94] & 0.95 [0.92, 0.97] & 0.01 [0.01, 0.01] \\
Qwen-2.5 IOI & 3 & 0.83 [0.76, 0.87] & 0.93 [0.93, 0.94] & 0.94 [0.92, 0.95] & 0.01 [0.01, 0.01] \\
Qwen-2.5 MCQA & 3 & 0.95 [0.94, 0.97] & 1.01 [1.01, 1.01] & 0.99 [0.99, 1.00] & 0.00 [0.00, 0.00] \\
Llama-3.1 IOI & 3 & 0.97 [0.92, 1.01] & 1.03 [1.02, 1.04] & 1.00 [0.99, 1.01] & 0.01 [0.01, 0.01] \\
Llama-3.1 MCQA & 3 & 1.01 [1.01, 1.01] & 1.00 [1.00, 1.01] & 1.00 [1.00, 1.01] & 0.00 [0.00, 0.01] \\
Llama-3.1 Arith.\ $+$ & 3 & 0.98 [0.98, 0.99] & 0.99 [0.99, 0.99] & 0.98 [0.97, 0.98] & 0.00 [0.00, 0.00] \\
Llama-3.1 Arith.\ $-$ & 3 & 0.96 [0.96, 0.97] & 0.98 [0.98, 0.98] & 0.97 [0.97, 0.98] & 0.00 [0.00, 0.00] \\
Llama-3.1 ARC-E & 3 & 0.97 [0.96, 0.98] & 0.99 [0.99, 0.99] & 0.99 [0.98, 0.99] & 0.01 [0.01, 0.02] \\
Llama-3.1 ARC-C & 3 & 1.01 [1.00, 1.01] & 1.01 [1.01, 1.01] & 1.00 [0.99, 1.01] & 0.01 [0.01, 0.01] \\
\bottomrule
\end{tabular}
\end{table}

\subsection{Other starting circuits}
\label{app:warmstart}

AES improvements are not solely due to EAP-IG. On GPT-2 and Qwen, we also start it from the top-$k$ circuits of CEAP at each budget, with the same settings and one run each (Table~\ref{tab:app-warm}). From CEAP, AES reaches results comparable to those it reaches from EAP-IG. On Qwen IOI at 0.1\%, for example, it raises faithfulness from 0.32 to 0.83.

\begin{table}[h]
\centering
\small
\caption{AES from different starting circuits (one run each). Each entry gives the starting circuit's value $\to$ the AES circuit's value, for held-out faithfulness at three budgets and for CMD.}
\label{tab:app-warm}
\begin{tabular}{llcccc}
\toprule
Pair & Start & Faith.\ 0.1\% & Faith.\ 0.5\% & Faith.\ 1\% & CMD \\
\midrule
GPT-2 IOI & EAP-IG & 0.01 $\to$ 0.11 & 0.53 $\to$ 0.94 & 0.74 $\to$ 0.97 & 0.03 $\to$ 0.01 \\
 & CEAP & 0.02 $\to$ 0.23 & 0.51 $\to$ 0.91 & 0.82 $\to$ 0.96 & 0.03 $\to$ 0.01 \\
\midrule
Qwen-2.5 IOI & EAP-IG & 0.33 $\to$ 0.76 & 0.69 $\to$ 0.93 & 0.86 $\to$ 0.92 & 0.01 $\to$ 0.01 \\
 & CEAP & 0.32 $\to$ 0.83 & 0.59 $\to$ 0.94 & 0.71 $\to$ 0.95 & 0.01 $\to$ 0.01 \\
\midrule
Qwen-2.5 MCQA & EAP-IG & 0.32 $\to$ 0.94 & 0.46 $\to$ 1.01 & 0.56 $\to$ 0.99 & 0.10 $\to$ 0.00 \\
 & CEAP & 0.26 $\to$ 0.93 & 0.58 $\to$ 1.00 & 0.74 $\to$ 1.01 & 0.05 $\to$ 0.00 \\
\bottomrule
\end{tabular}
\end{table}

\subsection{How far circuits move}
\label{app:diversity}

\begin{figure}[h]
    \centering
    \includegraphics[width=0.8\linewidth]{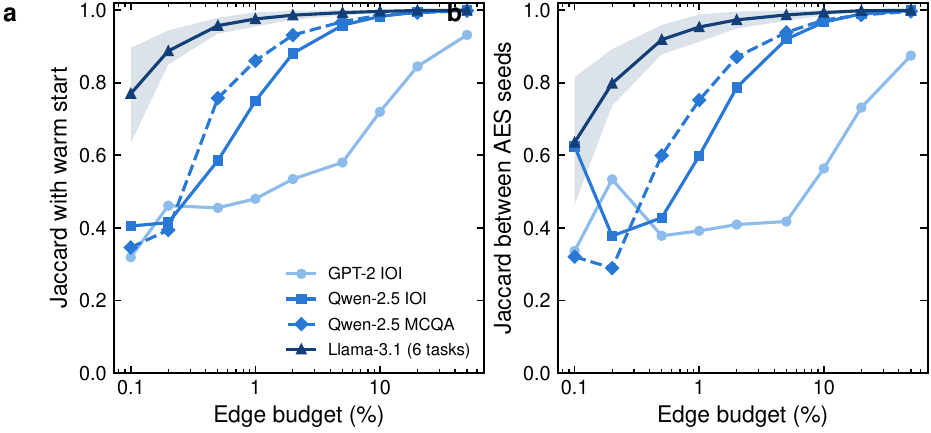}
    \caption{\textbf{AES changes circuits most at small budgets.} \textbf{(a)} Jaccard similarity between each AES circuit and its starting circuit, averaged over three runs. \textbf{(b)} Mean pairwise Jaccard similarity between the three runs. Llama-3.1 shows the mean over its six tasks, with a band spanning the tasks.}
    \label{fig:app-diversity}
\end{figure}

Where do improvements come from? Does AES substantially change the original circuit? How similar are different final circuits to each other? Figure~\ref{fig:app-diversity} measures how much AES changes its starting circuit, and how much independent runs agree, using the Jaccard similarity of their active edge sets. AES finds more dissimilar circuits at smaller budgets. At 0.1\%, AES circuits share only a third of their edges with the starting circuit on GPT-2 IOI (0.32) and Qwen MCQA (0.35), and runs share a similar fraction with one another (0.34 and 0.32). By 10\%, AES changes Qwen and Llama circuits very little (Jaccard 0.97--1.00 with the start), which makes sense for two reasons: 1) large circuits are already very good, and 2) at bigger sizes, these circuits are likely over-complete. Llama circuits change least at every budget.

\section{Paths between circuits}\label{app:paths}

\paragraph{Construction.}
For two circuits $A$ and $B$, a shortest mutational path uses only mutations that move the circuit toward $B$. Each mutation swaps an edge that only $A$ contains for an edge that only $B$ contains. Once one side is used up, the remaining steps add or drop single edges. The path therefore has the minimum length, $\max(|A\setminus B|, |B\setminus A|)$, which ranges from 25 to 55 mutations between the six final AES circuits. We order this set of mutations in the following ways:
\begin{itemize}
    \item \emph{Greedy} $A \to B$: at each step, score 10 randomly chosen remaining mutations and apply the one with the lowest loss.
    \item \emph{Greedy} $B \to A$: the same, starting from $B$.
    \item \emph{Random}: five random orderings, with no selection.
\end{itemize}
Every circuit along a path is pruned and scored on the 1{,}000 training prompts. The \emph{barrier} of a path is the highest loss seen minus the loss of the worse endpoint, $\max(\mathcal{L}_A, \mathcal{L}_B)$, so a barrier of 0 means the path never rises above the worse final. We call a path near-neutral if its barrier is within $\epsilon = 0.015$ (two paired standard errors of the loss over prompts). The \emph{dip} is the lowest loss along the path minus the loss of the better endpoint; a negative dip means the path passes through a circuit that is fitter than either final.

\begin{figure*}[t]
    \centering
    \includegraphics[width=\textwidth]{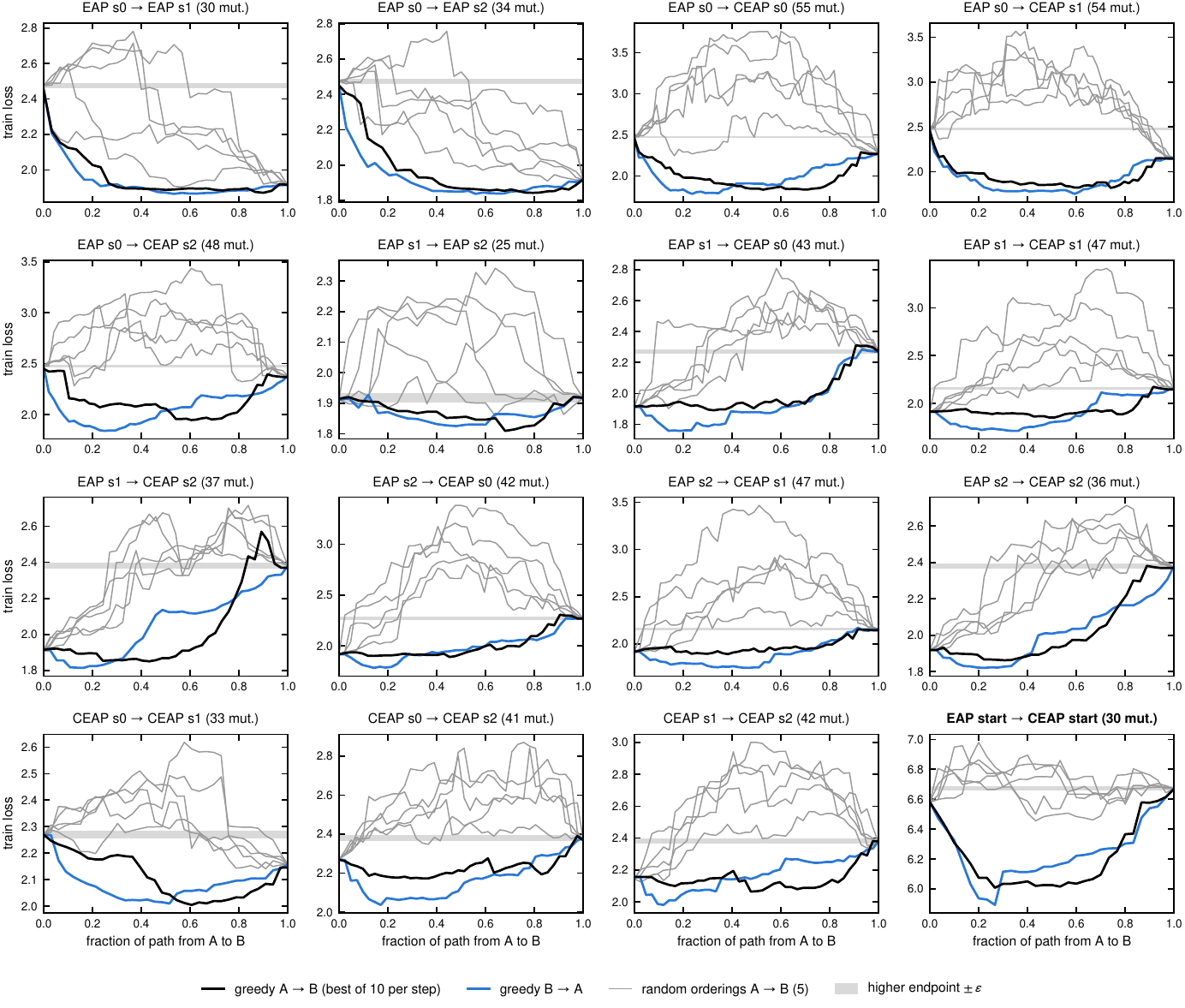}
    \caption{\textbf{Final circuits are connected by near-neutral mutational paths.} Qwen-2.5, IOI, 0.1\% budget. Each panel shows the training loss along the shortest mutational path between two final circuits (EAP: AES from the EAP-IG warm start; CEAP: from the CEAP warm start; s0--s2: seeds), against the fraction of the path completed. Black: greedy order from $A$ to $B$ (best of 10 candidate mutations per step). Blue: greedy order from $B$ to $A$, drawn from $A$'s side. Grey: five random orderings of the same mutations. The shaded band marks the higher endpoint $\pm\epsilon$, two paired standard errors. The last panel shows the path between the two warm starts.}
    \label{fig:paths}
\end{figure*}

\paragraph{Results.}
Figure~\ref{fig:paths} shows every path along with a summary in Table~\ref{tab:paths}. For all 15 pairs of finals, at least one greedy direction is near-neutral (largest barrier of the better direction: 0.014), and 24 of the 30 greedy paths are near-neutral. Random orderings, on the other hand, climb well above both endpoints, with median barriers of 0.09--0.91 per pair. The finals are therefore connected along specific routes, which search cannot find by chance alone. Every greedy path dips below both endpoints, by a median of 0.10 (up to 0.54). The deepest dips occur on paths from EAP-IG seed 0, the least fit final. The last panel shows the path between the two warm starts, which dips 0.57--0.69 below both of them.

\paragraph{Held-out check.}
Because the greedy path are selected on training loss, a dip could reflect overfitting to the training prompts. We therefore rescored the two endpoints and the lowest-loss circuit of each greedy path on 1{,}000 held-out test prompts. All 30 paths still dip below both endpoints, by a median of 0.16 (0.03--0.60).

\begin{table}[t]
    \centering
    \caption{Barriers and dips along shortest paths between final circuits (training loss). Barrier: highest loss along the path minus the worse endpoint's loss. Dip: lowest loss along the path minus the better endpoint's loss, the deeper of the two greedy directions. Random: median barrier of five random orderings.}
    \label{tab:paths}
    \small
    \begin{tabular}{lrrrrr}
        \toprule
        Pair & Length & \multicolumn{2}{c}{Barrier (greedy)} & Dip & Barrier \\
             &        & $A \to B$ & $B \to A$ &  & (random) \\
        \midrule
        EAP s0 -- EAP s1   & 30 & 0.000 & 0.000 & $-0.051$ & 0.240 \\
        EAP s0 -- EAP s2   & 34 & 0.000 & 0.000 & $-0.081$ & 0.092 \\
        EAP s1 -- EAP s2   & 25 & 0.003 & 0.010 & $-0.105$ & 0.331 \\
        CEAP s0 -- CEAP s1 & 33 & 0.000 & 0.000 & $-0.148$ & 0.223 \\
        CEAP s0 -- CEAP s2 & 41 & 0.021 & 0.000 & $-0.232$ & 0.471 \\
        CEAP s1 -- CEAP s2 & 42 & 0.000 & 0.000 & $-0.176$ & 0.513 \\
        EAP s0 -- CEAP s0  & 55 & 0.000 & 0.000 & $-0.486$ & 0.865 \\
        EAP s0 -- CEAP s1  & 54 & 0.000 & 0.000 & $-0.403$ & 0.859 \\
        EAP s0 -- CEAP s2  & 48 & 0.000 & 0.000 & $-0.541$ & 0.657 \\
        EAP s1 -- CEAP s0  & 43 & 0.041 & 0.014 & $-0.155$ & 0.394 \\
        EAP s1 -- CEAP s1  & 47 & 0.029 & 0.000 & $-0.199$ & 0.648 \\
        EAP s1 -- CEAP s2  & 37 & 0.200 & 0.000 & $-0.097$ & 0.318 \\
        EAP s2 -- CEAP s0  & 42 & 0.037 & 0.001 & $-0.134$ & 0.906 \\
        EAP s2 -- CEAP s1  & 47 & 0.009 & 0.016 & $-0.170$ & 0.757 \\
        EAP s2 -- CEAP s2  & 36 & 0.012 & 0.000 & $-0.098$ & 0.266 \\
        \midrule
        EAP start -- CEAP start & 30 & 0.000 & 0.000 & $-0.687$ & 0.224 \\
        \bottomrule
    \end{tabular}
\end{table}

\end{document}